\pdfoutput=1
\documentclass[10pt,journal,compsoc]{IEEEtran}

\usepackage{amsmath,amssymb,amsthm,mathtools,bm}
\usepackage{graphicx}
\usepackage{booktabs,multirow,array}
\usepackage{adjustbox}
\usepackage{algorithm}
\usepackage{algpseudocode}
\usepackage{enumitem}
\usepackage{xcolor}
\usepackage{tikz}
\usepackage{cite}
\usepackage[hidelinks]{hyperref}
\hypersetup{pdfauthor={Zhenzhi Tang, Yixiao Shan, Ruilin Gao}}

\newtheorem{theorem}{Theorem}
\newtheorem{proposition}{Proposition}
\newtheorem{lemma}{Lemma}
\newtheorem{corollary}{Corollary}
\theoremstyle{definition}

\newtheorem{assumption}{Assumption}

\usepackage{eso-pic}
\AddToShipoutPictureBG*{\AtPageLowerLeft{\put(\LenToUnit{0.5\paperwidth},\LenToUnit{14pt}){\makebox(0,0)[b]{\parbox{\textwidth}{\centering\footnotesize This work has been submitted to the IEEE for possible publication. Copyright may be transferred without notice, after which this version may no longer be accessible.}}}}}
\begin{document}

\title{Redundancy as Insurance: Supervised Feature Selection for Doubly Incomplete Multi-View Multi-Label Data}

\author{Zhenzhi~Tang, Yixiao~Shan, and~Ruilin~Gao%
\IEEEcompsocitemizethanks{\IEEEcompsocthanksitem The authors are with the Information Networking Institute, Carnegie Mellon University, Pittsburgh, PA 15213 USA. E-mail: \{zhenzhit, yixiaosh, ruiling\}@andrew.cmu.edu.
\IEEEcompsocthanksitem Yixiao Shan and Ruilin Gao contributed equally to this work. (Corresponding author: Zhenzhi Tang.)}}

\markboth{Submitted to IEEE Transactions on Knowledge and Data Engineering}{Tang \MakeLowercase{\textit{et al.}}: Redundancy as Insurance}

\IEEEtitleabstractindextext{%
\begin{abstract}
Multi-view multi-label data are often doubly incomplete, with whole views missing for many samples and many labels unknown. Previous studies on feature selection have long regarded redundancy as a cost. However, we find that with missing views it becomes an asset, because a feature duplicating a selected feature of another view insures against that view's absence. We prove rigorously that the value of this insurance decreases linearly in how often the two views co-occur. From the deployment objective behind this result we derive MOSAIC, to our knowledge the first supervised feature selection method for such data. Supervised multi-view multi-label selectors require complete views, and selectors for incomplete views cannot use the labels. MOSAIC needs no imputation and scales linearly in the sample size. Its pattern-wise witness rule charges redundancy only where both features are present. We further prove that, under random missingness, the sample size for recovering its population selection is governed by how often pairs of views co-occur, not by the share of complete samples. On 13 benchmarks in four missing-data scenarios, MOSAIC attains the best average rank against nine recent methods from 2023 to 2026 and is significantly better than each.
\end{abstract}


}

\maketitle
\IEEEdisplaynontitleabstractindextext
\IEEEpeerreviewmaketitle

\section{Introduction}\label{sec:intro}

Many prediction tasks observe each object through several groups of features, or views, and assign it several labels at once: an image is described by colour, texture and gist descriptors and tagged with the objects it shows; a patient is described by several examinations and may have several diagnoses. Multi-view multi-label feature selection keeps a small subset of the original features that predicts all labels well. The topic is active, with sparse regression methods that couple the views through shared latent structure \cite{zhang2020msfs,hao2024hybrid,hao2025ugrfs,hao2025embedded} and information-theoretic criteria that relate every feature to every label \cite{han2024rrfs,gao2023stfs,han2025lsrifs,liu2026cirfs}.

Real multi-view data are rarely complete. A sensor fails, an examination is not ordered, a document has no image; whole views are then missing for a sample. Labels are incomplete as well, because annotating every label of every sample is expensive; such data are called doubly incomplete \cite{liu2023dicnet}. Incomplete multi-view multi-label \emph{classification} has become a standard problem with a standard protocol, in which half of the views and half of the training labels are missing \cite{tan2018imvwl,liu2023dicnet,deng2026tucker}. Feature selection has not followed. The supervised multi-view multi-label selectors assume complete views and complete labels, so in practice they are run on imputed features. The feature selection methods built for incomplete multi-view data, such as TIME-FS \cite{huang2025timefs} and TERUIMUFS \cite{yang2025tensor}, read only the observed views, but they are unsupervised and cannot use the labels at all.

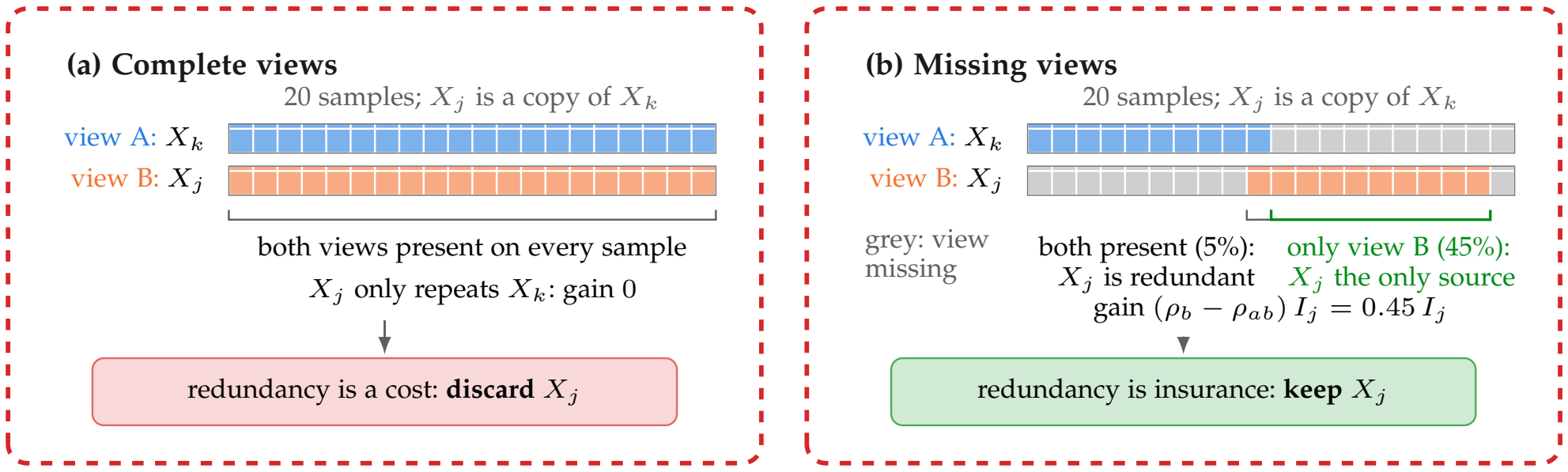
\begin{figure*}[t]
\centering
\resizebox{0.72\textwidth}{!}{\begin{tikzpicture}[x=0.3cm,y=0.3cm,font=\scriptsize]
\definecolor{vA}{HTML}{257de0}\definecolor{vB}{HTML}{f47230}
\definecolor{miss}{HTML}{cfcfcf}\definecolor{ink}{HTML}{191919}
\definecolor{bad}{HTML}{d62728}\definecolor{good}{HTML}{008a17}\definecolor{head}{HTML}{8a4b2a}
\foreach \px/\ttl/\full in {0/{(a) Complete views}/1, 24.6/{(b) Missing views}/0} {
\begin{scope}[shift={(\px,0)}]
  \draw[bad,dashed,rounded corners=5pt,line width=1.2pt] (-0.9,-0.7) rectangle (22.3,13.3);
  \node[anchor=west,font=\footnotesize\bfseries,text=ink] at (0.5,11.5) {\ttl};
  \node[anchor=east] at (5.6,9.3) {\textcolor{vA}{view A:} $X_k$};
  \node[anchor=east] at (5.6,8.0) {\textcolor{vB}{view B:} $X_j$};
  \node[anchor=south,text=ink!70,inner sep=1pt] at (13.4,9.95) {20 samples; $X_j$ is a copy of $X_k$};
  \foreach \i in {1,...,20} {
    \pgfmathsetmacro{\x}{5.9+(\i-1)*0.75}
    \pgfmathtruncatemacro{\a}{ifthenelse(\full==1 || \i<=10,1,0)}
    \pgfmathtruncatemacro{\b}{ifthenelse(\full==1 || (\i>=10 && \i<=19),1,0)}
    \ifnum\a=1 \fill[vA!60] (\x,8.85) rectangle (\x+0.75,9.75); \else \fill[miss] (\x,8.85) rectangle (\x+0.75,9.75); \fi
    \ifnum\b=1 \fill[vB!60] (\x,7.55) rectangle (\x+0.75,8.45); \else \fill[miss] (\x,7.55) rectangle (\x+0.75,8.45); \fi
  }
  \draw[step=0.75,white,line width=0.5pt,xshift=5.9*0.3cm,yshift=8.85*0.3cm] (0,0) grid (15,0.9);
  \draw[step=0.75,white,line width=0.5pt,xshift=5.9*0.3cm,yshift=7.55*0.3cm] (0,0) grid (15,0.9);
  \draw[ink!60,line width=0.3pt] (5.9,8.85) rectangle (20.9,9.75) (5.9,7.55) rectangle (20.9,8.45);
\end{scope}}
\draw[ink!70,line width=0.5pt] (5.9,7.1) -- (5.9,6.8) -- (20.9,6.8) -- (20.9,7.1);
\node[anchor=north] at (13.4,6.7) {both views present on every sample};
\node[anchor=north] at (13.4,5.4) {$X_j$ only repeats $X_k$: gain $0$};
\draw[-latex,ink!70,line width=0.6pt] (10.7,3.7) -- (10.7,2.65);
\node[draw=bad!70,fill=bad!18,rounded corners=3pt,line width=0.5pt,minimum width=5.4cm,minimum height=0.62cm]
  at (10.7,1.5) {redundancy is a cost: \textbf{discard} $X_j$};
\begin{scope}[shift={(24.6,0)}]
\draw[ink!70,line width=0.5pt] (12.65,7.1) -- (12.65,6.8) -- (13.4,6.8) -- (13.4,7.1);
\draw[good,line width=0.7pt] (13.4,7.1) -- (13.4,6.8) -- (20.15,6.8) -- (20.15,7.1);
\node[anchor=north east,align=right] at (13.3,6.7) {both present (5\%):\\$X_j$ is redundant};
\node[anchor=north west,align=left,text=good] at (13.5,6.7) {only view B (45\%):\\$X_j$ the only source};
\node[anchor=west,text=ink!70] at (0.5,6.1) {grey: view};
\node[anchor=west,text=ink!70] at (0.5,5.2) {missing};
\node[anchor=north,inner sep=1pt] at (13.4,4.6) {gain $(\rho_b-\rho_{ab})\,I_j=0.45\,I_j$};
\draw[-latex,ink!70,line width=0.6pt] (10.7,3.2) -- (10.7,2.65);
\node[draw=good!70,fill=good!18,rounded corners=3pt,line width=0.5pt,minimum width=5.4cm,minimum height=0.62cm]
  at (10.7,1.5) {redundancy is insurance: \textbf{keep} $X_j$};
\end{scope}
\end{tikzpicture}}
\caption{Redundancy with complete and with missing views. $X_j$ (view B) is a copy of the selected feature $X_k$ (view A). (a) With complete views the copy adds nothing. (b) With each view present for half of the samples and both for 5\%, the copy is the only source of its information on 45\% of them and keeps the gain $(\rho_b-\rho_{ab})\,I_j$ of Corollary~\ref{cor:insurance} ($\rho_b$, $\rho_{ab}$: probabilities that view B and that both views are present; $I_j$: relevance of $X_j$).}\label{fig:insurance}
\end{figure*}

Feature selection has long treated redundancy as a cost: of two features that carry the same information about the labels, a selector keeps one and discards the other. The starting point of this paper is that with missing views redundancy becomes insurance. When the views of the two features are not always present together, the second feature is the only source of that information on every sample on which the first view is missing, and its value grows with how rarely the two views co-occur (Corollary~\ref{cor:insurance}). With two views each present for half of the samples and together for 5\% of them, a cross-view copy still contributes 45\% of its relevance, whereas a criterion for complete data gives it none (Fig.~\ref{fig:insurance}). Redundancy should therefore be charged only in the availability patterns in which both features are present; charging it everywhere loses exactly the insurance value (Proposition~\ref{prop:score}). To our knowledge, no existing selector makes this distinction.

The usual workaround, filling in the missing values and treating unknown labels as negatives, changes the quantities that information-theoretic criteria compute: imputed features of a view share the pattern of their imputed entries, which inflates their redundancy, and unknown-as-negative labels silently reweight the labels (Section~\ref{sec:problem}).

This paper proposes MOSAIC, to our knowledge the first supervised feature selection method for multi-view multi-label data with both missing views and missing labels. Instead of filling in values, it pools evidence across the view-availability patterns, and the whole method follows from one quantity: the information that the selected features carry under the patterns met at deployment. Bounding the gain of a candidate in every pattern by a selected feature that is present gives the pattern-wise \emph{witness rule}, which charges redundancy only where both features are present and so keeps the insurance. Every term of the rule is the information of one low-order contingency table, estimated from \emph{co-observed evidence}: the table pools the samples of all patterns that observe its variables, so no value is invented. The tables, which like the tiles of a mosaic cover different parts of the data, then differ in support, and a \emph{support calibration} puts them on a common scale before the rule compares them.

Our contributions are the following.
\begin{itemize}[leftmargin=*,itemsep=1pt]
\item \emph{A method derived from one objective.} We propose MOSAIC, to our knowledge the first supervised feature selection method for doubly incomplete multi-view multi-label data, derived in full from the information available at deployment. It needs no imputation, no sample graph and no iterative optimisation, and its cost is linear in the sample size.
\item \emph{Redundancy as insurance.} We show that the information available at deployment decomposes over the view-availability patterns (Proposition~\ref{prop:decomp}), that a cross-view copy of a selected feature keeps an insurance value that decreases linearly in the probability that the two views co-occur (Corollary~\ref{cor:insurance}), and that charging redundancy against every selected feature loses exactly this value (Proposition~\ref{prop:score}). We also quantify how imputation distorts redundancy and relevance (Proposition~\ref{prop:impute}) and how unknown-as-negative labels reweight the labels (Proposition~\ref{prop:labels}).
\item \emph{Finite-sample guarantee.} For views and labels missing independently of the data, we give a finite-sample condition under which MOSAIC recovers the selection of its population score (Theorem~\ref{thm:recovery} and Corollary~\ref{cor:samplesize}). The sample size is governed by how often pairs of views are present together, not by the fraction of complete samples; on synthetic data MOSAIC needs about sixteen times fewer samples than complete-case estimation of the same score.
\item \emph{Experiments.} On 13 multi-view multi-label benchmarks in four missing-data scenarios, MOSAIC attains the best average rank among nine recent methods published from 2023 to 2026 in every scenario, ranks first on 34 of the 36 combinations of metric and scenario and is significantly better than all nine competitors; the ranking holds under other classifiers, imputations, missingness mechanisms and missing rates. In a controlled experiment, the less often two sources co-occur, the more MOSAIC gains over charging redundancy against every selected feature.
\end{itemize}

\section{Related work}\label{sec:related}

\textit{Multi-label feature selection.} Multi-label feature selection methods are commonly grouped by how they fuse the information of the labels \cite{qian2023survey}. Information-theoretic filters score features through low-order mutual information between a feature, a label and the selected features: PMU \cite{lee2013pmu} trades relevance against redundancy, LRFS \cite{zhang2019lrfs} and DCR-MFS \cite{zhang2021dcr} refine the relevance term with label redundancy, STFS \cite{gao2023stfs} unifies low-order criteria, and LSRIFS \cite{han2025lsrifs} and CIRFS \cite{liu2026cirfs} change how the label-wise terms are aggregated. Conditional criteria such as CMIM \cite{fleuret2004}, which keeps for every candidate the smallest conditional information given any selected feature, arise as low-order approximations of the joint information \cite{brown2012}. Embedded methods learn sparse regression or latent label structures \cite{zhang2025pseudo,deng2026decoupled,li2025fusion}, and missing labels have been addressed with weak-label fusion \cite{dai2025weaklabel}. In single-view data, missing feature values, alone \cite{dai2025missing} or with missing labels \cite{dai2025instance}, are recovered inside a sparse model. MOSAIC recovers neither and treats a missing view as an availability pattern rather than as missing entries. The other methods assume that every feature is observed for every sample.

\textit{Multi-view multi-label feature selection.} MSFS \cite{zhang2020msfs} combines view-weighted graph regularisation with sparse regression, RRFS \cite{han2024rrfs} defines relevance and redundancy coefficients within and between views, DHLI \cite{hao2024hybrid} identifies noisy labels with a hybrid-label model, UGRFS \cite{hao2025ugrfs} reconstructs a global view with sample-wise uncertainty, and EF2FS \cite{hao2025embedded} fuses the views in an embedded model. More recent works use structural entropy \cite{peng2026sehfs}, graph-fusion guided reconstruction \cite{chen2026graph}, attention networks \cite{liu2026attention} or fuzzy mutual information with noisy labels \cite{dai2026commonality}, and for single-label multi-view data a balanced loss counters class imbalance \cite{li2026balanced}. These methods require every view of every sample; with missing views they must be preceded by imputation.

\textit{Feature selection for incomplete multi-view data.} A separate line of work selects features from incomplete multi-view data without labels, learning a consensus structure from the observed parts of the views and imputing or down-weighting the missing samples inside the optimisation: incremental selection for dynamic incomplete views \cite{huang2023incremental}, TIME-FS \cite{huang2025timefs}, which couples selection with tensorial missing-view imputation, and TERUIMUFS \cite{yang2025tensor}, which handles views with unequal missing rates. These methods are evaluated by clustering and cannot use labels. For single-label data with sources missing block-wise, iMSF \cite{yuan2012imsf} groups the samples by their available sources and learns jointly sparse models across the groups, and iSFS \cite{xiang2014isfs} shares the parameters across the missing patterns and weights the sources. Like MOSAIC they need no imputation. They model one fully observed label, so they handle neither several labels nor missing labels, and they give no account of redundancy across views. To our knowledge, no supervised feature selection method handles multi-view multi-label data with both missing views and missing labels without imputation.

\textit{Incomplete multi-view multi-label classification.} Learning classifiers from data with missing views and missing labels is well studied, from matrix factorisation \cite{tan2018imvwl} to deep contrastive networks \cite{liu2023dicnet} and tensor decompositions \cite{deng2026tucker}. These methods produce latent representations or predictions, not a subset of the original features; we adopt their protocol, in which views and training labels are removed at random.

\textit{Estimation from incomplete and finite samples.} Available-case analysis, or pairwise deletion, estimates every moment on the samples on which its variables are observed and is consistent when the data are missing completely at random, whereas single imputation distorts the dependence between variables \cite{little2019}; plug-in estimates of mutual information are biased upwards by about the degrees of freedom of the table divided by twice the sample size \cite{miller1955}. These results concern a fixed quantity. In feature selection with missing views the quantity itself depends on the availability patterns: which tables enter, with which weight, and which of them are compared is decided by the deployment objective of Section~\ref{sec:problem}.

\section{Problem setting}\label{sec:problem}

\subsection{Data, notation and missingness}\label{sec:notation}
Let $X=(X_1,\dots,X_d)$ be the features, each taking at most $B$ values after discretisation (Section~\ref{sec:method}); for the analysis the discretisation is regarded as fixed. The features are partitioned into $V$ views $G_1,\dots,G_V$, $u(j)$ denotes the view of feature $j$, and $u(S)=\{u(k):k\in S\}$ for a set $S$ of features. A view is a group of features that are present or missing together, so the partition can be read off the masks; splitting a view into sub-views that are always present together changes no table and no pattern probability, and hence not the ranking of MOSAIC. The labels are $Y=(Y_1,\dots,Y_q)\in\{0,1\}^q$. The view mask $M\in\{0,1\}^V$ records which views are present and the label mask $\Omega\in\{0,1\}^q$ which labels are known. We identify a mask with its availability pattern $m=\{v:M_v=1\}$ and write
\begin{gather*}
O_m=\bigcup_{v\in m}G_v,\qquad \pi_m=P(M=m),\\ \rho_v=P(M_v=1),\qquad \rho_{uv}=P(M_u=M_v=1)
\end{gather*}
for the features observed under $m$, the probability of $m$, the availability of view $v$ and the co-availability of views $u$ and $v$; $\gamma_{u\mid v}=\rho_{uv}/\rho_v$ is the probability that view $u$ is present when view $v$ is present. The training data are $n$ independent copies $(X_i,Y_i,M_i,\Omega_i)$ of $(X,Y,M,\Omega)$, of which only the features of the present views, $X_{i,O_{M_i}}$, and the known labels, $\{Y_{il}:\Omega_{il}=1\}$, are recorded. Given a budget $K$, the task is to select a subset $S$ of $K$ features that predicts all labels well. Logarithms are natural unless a value is given in bits; $H$, $I$ and $h$ denote entropy, mutual information and the binary entropy function.

\begin{assumption}[Missingness independent of the data]\label{ass:mcar}
The masks $(M,\Omega)$ are independent of $(X,Y)$.
\end{assumption}

The assumption allows the availability to differ between views and the annotation rate between labels, and $M$ and $\Omega$ may depend on each other; it holds for the missingness protocols of incomplete multi-view multi-label classification used in Section~\ref{sec:experiments}, which also examines four mechanisms that violate it. Under Assumption~\ref{ass:mcar}, the conditional distribution of $(X,Y)$ given any event of the masks equals its unconditional distribution. The deployment objective below is defined without the assumption; the assumption is used to simplify it and to analyse the estimates.

\subsection{The deployment objective}
A model built on $S$ meets new samples with their own availability pattern. In incomplete multi-view classification, test samples miss views in the same way as training samples, and the mask is visible to the model. For a sample with pattern $m$ the model can use only the selected features of the present views, $X_{S\cap O_m}$, together with the mask itself. The relevant quantity for label $l$ is therefore $I(Y_l;M,X_{S\cap O_M})$, the information that the mask and the available selected features carry about the label.

\begin{proposition}[Deployment information and the gain of a candidate]\label{prop:decomp}
Let $S$ be a subset of the features.
\begin{enumerate}[label=(\roman*),wide=0pt,itemsep=0pt,topsep=2pt]
\item For every label $l$,
\begin{equation}\label{eq:decomp}
\begin{split}I\big(Y_l;M,X_{S\cap O_M}\big)&=I(Y_l;M)\\&\quad+\sum_m\pi_m\,I\big(Y_l;X_{S\cap O_m}\,\big|\,M=m\big).\end{split}
\end{equation}
Under Assumption~\ref{ass:mcar}, $I(Y_l;M)=0$, the conditioning on $M=m$ can be dropped, and
\begin{multline}\label{eq:decomp-mcar}
\sum_m\pi_m\,I\big(Y_l;X_{S\cap O_m}\big)=I(Y_l;X_S)\\
-\sum_m\pi_m\,I\big(Y_l;X_{S\setminus O_m}\mid X_{S\cap O_m}\big).
\end{multline}
\item Let $J(S)$ be the part of Eq.~(\ref{eq:decomp}) that depends on $S$, summed over the labels,
\begin{equation}\label{eq:objective}
J(S)=\sum_{l=1}^{q}\sum_m\pi_m\,I\big(Y_l;X_{S\cap O_m}\,\big|\,M=m\big).
\end{equation}
For every candidate $j\notin S$,
\begin{equation}\label{eq:gain}
\begin{split}G(j\mid S)&:=J(S\cup\{j\})-J(S)\\&=\sum_{l=1}^{q}\sum_{m\ni u(j)}\pi_m\,I\big(Y_l;X_j\,\big|\,X_{S\cap O_m},M=m\big),\end{split}
\end{equation}
and under Assumption~\ref{ass:mcar} the conditioning on $M=m$ can be dropped.
\end{enumerate}
\end{proposition}

The first term of Eq.~(\ref{eq:decomp}) does not depend on $S$; it is the information of the mask itself, which a classifier can use at no cost. Selection is therefore responsible only for the second term, the deployment objective $J(S)$ of Eq.~(\ref{eq:objective}), which weighs the information of a subset under every pattern by how often the pattern occurs. It requires only that the patterns at deployment follow the same distribution as in training. By Eq.~(\ref{eq:decomp-mcar}), it equals the complete-data objective $\sum_lI(Y_l;X_S)$ minus, for every pattern, the information that the selected features of the absent views add to those of the present views: a subset whose information is concentrated in rarely available views loses much of it. The objective sums the information of the labels one at a time, as do classifiers that score every label separately, such as ML-kNN; the joint information $I(Y;X_S)$ would need samples with all $q$ labels known, which have probability $2^{-q}$ when half of the entries are unknown independently.

With complete data there is a single pattern, and Eq.~(\ref{eq:gain}) is the conditional information $\sum_lI(Y_l;X_j\mid X_S)$ that greedy information-theoretic selectors approximate. With incomplete views the conditioning set changes from pattern to pattern, and redundancy acquires a different meaning.

\begin{corollary}[Cross-view redundancy is insurance]\label{cor:insurance}
Let Assumption~\ref{ass:mcar} hold, let $j$ be a candidate of view $b=u(j)$ and write $I_j=\sum_lI(Y_l;X_j)$.
\begin{enumerate}[label=(\roman*),wide=0pt,itemsep=0pt,topsep=2pt]
\item For a single selected feature $k$ of another view $a=u(k)\neq b$,
\begin{equation}\label{eq:insurance}
G(j\mid\{k\})=\rho_{ab}\sum_lI(Y_l;X_j\mid X_k)+(\rho_b-\rho_{ab})\,I_j .
\end{equation}
\item If $X_j$ is a function of $X_k$ for every $k\in S$, then
\begin{equation}\label{eq:copy}
G(j\mid S)=P\big(M_b=1,\ M_v=0\ \forall\,v\in u(S)\big)\,I_j .
\end{equation}
In particular, a copy of a selected feature of the same view gains nothing, and a copy of a single selected feature of another view $a$ gains $\rho_b\,(1-\gamma_{a\mid b})\,I_j$.
\end{enumerate}
\end{corollary}

The value of a cross-view copy thus decreases linearly in the probability $\gamma_{a\mid b}$ that view $a$ is present when view $b$ is, and vanishes only when this probability is one. In the example of Fig.~\ref{fig:insurance}, $\gamma_{a\mid b}=0.1$ and a cross-view copy keeps $0.5\times0.9=45\%$ of its relevance, whereas a criterion for complete data gives it no value at all. A criterion for incomplete views should therefore charge redundancy only where both features are present; Proposition~\ref{prop:score} in Section~\ref{sec:method} quantifies what is lost otherwise.

\subsection{What imputation and unknown-as-negative labels do}\label{sec:pitfalls}
Filling in the missing values and treating unknown labels as negatives, the usual way to apply a complete-data selector, changes the quantities that selectors compute by amounts that can be stated exactly. Consider a view $u$ with availability $\rho_u\in(0,1)$. For a feature $j\in G_u$, let $\tilde X_j$ be $X_j$ with its missing entries replaced by a symbol $\star$ that the observed values never take, as when missingness is coded as a category of its own, and let $\bar X_j$ be $X_j$ with its missing entries replaced by an observed value $c_j$, such as the bin of the mean.

\begin{proposition}[Imputation distorts redundancy and relevance]\label{prop:impute}
Let $j,k\in G_u$ and let $Y$ be a label.
\begin{enumerate}[label=(\roman*),wide=0pt,itemsep=0pt,topsep=2pt]
\item With missingness coded as a category,
\begin{align}
I(\tilde X_j;\tilde X_k)&=h(\rho_u)+\rho_u\,I\big(X_j;X_k\mid M_u=1\big),\label{eq:redundancy}\\
I(\tilde X_j;Y)&=I(M_u;Y)+\rho_u\,I\big(X_j;Y\mid M_u=1\big).\label{eq:relevance}
\end{align}
\item With imputation by observed values, $I(\bar X_j;\bar X_k)\le I(\tilde X_j;\tilde X_k)$ and $I(\bar X_j;Y)\le I(\tilde X_j;Y)$; under Assumption~\ref{ass:mcar}, $I(\bar X_j;Y)\le\rho_u\,I(X_j;Y)$.
\item Let Assumption~\ref{ass:mcar} hold and let $X_j$ and $X_k$ be independent with $P(X_j=c_j)<1$ and $P(X_k=c_k)<1$. Then $I(\bar X_j;\bar X_k)>0$; its closed form is~(S1) in the supplementary material.
\end{enumerate}
\end{proposition}

By Eq.~(\ref{eq:redundancy}), coding missingness as a category adds $h(\rho_u)$ to the redundancy of every pair of features of the view, one bit at $\rho_u=0.5$, whereas the information between a feature and a binary label $Y_l$ is at most $h(p_l)$, 0.29 bit for a label carried by 5\% of the samples. Imputation by observed values can only reduce the spurious term, but it does not remove it: by (iii), two independent features of a view become dependent. For two independent features uniform on three values and imputed by the middle value at $\rho_u=0.5$, the closed form gives $I(\bar X_j;\bar X_k)=\tfrac59\log_2\tfrac54=0.18$ bit. The spurious redundancy can therefore dominate the redundancy that relevance-minus-redundancy criteria subtract, and it differs between views with different availabilities. Relevance is affected in the opposite direction: under Assumption~\ref{ass:mcar} it shrinks to at most $\rho_u I(X_j;Y)$, and without the assumption, when the availability of a view is related to a label, every feature of the view inherits the spurious relevance $I(M_u;Y)$ of Eq.~(\ref{eq:relevance}), regardless of its observed values.

For the labels, let $\tilde Y_l=Y_l\Omega_l$ be label $l$ with unknown entries set to 0, $\omega_l=P(\Omega_l=1)$ and $p_l=P(Y_l=1)$.

\begin{proposition}[Unknown-as-negative labels reweight the labels]\label{prop:labels}
Let Assumption~\ref{ass:mcar} hold.
\begin{enumerate}[label=(\roman*),wide=0pt,itemsep=0pt,topsep=2pt]
\item $I(X;Y_l\mid\Omega_l=1)=I(X;Y_l)$, and $I(X;\tilde Y_l)\le\omega_l\,I(X;Y_l)$ for every joint distribution of $(X,Y_l)$.
\item If $P(Y_l=1\mid X=x)=p_l+\varepsilon\,\delta(x)$ for a bounded function $\delta$ with $E[\delta(X)]=0$ and $E[\delta(X)^2]>0$, then
\begin{equation}\label{eq:kappa}
\lim_{\varepsilon\to0}\frac{I(X;\tilde Y_l)}{I(X;Y_l)}=\kappa_l=\frac{\omega_l(1-p_l)}{1-\omega_lp_l}\le\omega_l .
\end{equation}
\end{enumerate}
\end{proposition}

The factor $\kappa_l$ differs from label to label. A multi-label criterion that sums label-wise information computed with unknown labels as negatives therefore weights the labels by their annotation rates and priors, without any statement of intent; for $\omega_l=0.5$ and $p_l$ between 0.01 and 0.3, $\kappa_l$ ranges from 0.50 down to 0.41, and by (i) no label keeps more than the share $\omega_l$ of its information. Computing each label's information on the samples where it is known removes this effect. The proofs of all results are given in Section~S1 of the supplementary material.

\section{MOSAIC}\label{sec:method}

\begin{figure*}[t]
\centering
\resizebox{0.8\textwidth}{!}{\begin{tikzpicture}[x=0.32cm,y=0.32cm,font=\scriptsize]
\definecolor{vA}{HTML}{257de0}\definecolor{vB}{HTML}{f47230}\definecolor{vC}{HTML}{00b894}
\definecolor{miss}{HTML}{cfcfcf}\definecolor{ink}{HTML}{191919}\definecolor{head}{HTML}{8a4b2a}
\definecolor{bad}{HTML}{d62728}\definecolor{good}{HTML}{008a17}
\tikzset{panel/.style={bad,dashed,rounded corners=5pt,line width=1.2pt},
         ttl/.style={anchor=west,font=\footnotesize\bfseries,text=ink},
         flow/.style={-latex,ink!75,line width=0.9pt},
         box/.style={draw=ink!55,fill=ink!7,rounded corners=3pt,line width=0.4pt,align=center,inner sep=3pt}}
\draw[panel] (0,0) rectangle (15.8,22.4);
\node[ttl] at (0.5,21.3) {(a) Incomplete data};
\begin{scope}[shift={(1.0,7.9)},y=0.4cm]
  \node at (1.5,8.75) {\textcolor{vA}{view A}};
  \node at (4.0,8.75) {\textcolor{vB}{B}};
  \node at (6.5,8.75) {\textcolor{vC}{view C}};
  \foreach \r/\a/\b/\c/\ya/\yb/\yc in {1/1/1/1/1/1/1, 2/1/0/1/1/0/1, 3/0/1/1/0/1/1, 4/1/1/0/1/1/0,
                                        5/1/1/1/0/1/1, 6/1/0/0/1/0/1, 7/0/1/1/1/1/0, 8/1/0/1/1/1/1} {
    \pgfmathsetmacro{\y}{8-\r}
    \ifnum\a=1 \fill[vA!58] (0,\y) rectangle (3,\y+1); \else \fill[miss] (0,\y) rectangle (3,\y+1); \fi
    \ifnum\b=1 \fill[vB!58] (3,\y) rectangle (5,\y+1); \else \fill[miss] (3,\y) rectangle (5,\y+1); \fi
    \ifnum\c=1 \fill[vC!58] (5,\y) rectangle (8,\y+1); \else \fill[miss] (5,\y) rectangle (8,\y+1); \fi
    \ifnum\ya=0 \node at (9.3,\y+0.5) {?}; \fi
    \ifnum\yb=0 \node at (10.3,\y+0.5) {?}; \fi
    \ifnum\yc=0 \node at (11.3,\y+0.5) {?}; \fi
  }
  \draw[step=1,white,line width=0.6pt] (0,0) grid (8,8);
  \draw[ink!60,line width=0.3pt] (0,0) rectangle (3,8) (3,0) rectangle (5,8) (5,0) rectangle (8,8);
  \foreach \i in {0,...,3} \draw[ink!35,line width=0.3pt] (8.8+\i,0) -- (8.8+\i,8);
  \foreach \i in {0,...,8} \draw[ink!35,line width=0.3pt] (8.8,\i) -- (11.8,\i);
  \node at (9.3,8.75) {$Y_1$};
  \node at (10.3,8.75) {$Y_2$};
  \node at (11.3,8.75) {$Y_3$};
  \draw[vA!80!black,line width=0.8pt] (1,0) rectangle (2,8);
  \draw[vC!70!black,line width=0.8pt] (5,0) rectangle (6,8);
  \node[anchor=north] at (1.5,-0.1) {$j$};
  \node[anchor=north] at (5.5,-0.1) {$k$};
  \node at (12.75,8.75) {$R$};
  \node at (13.75,8.75) {$A$};
  \foreach \r/\inR/\inA in {1/1/1, 2/1/1, 3/0/0, 4/1/0, 5/0/0, 6/1/0, 7/0/0, 8/1/1} {
    \pgfmathsetmacro{\y}{8-\r+0.5}
    \ifnum\inR=1 \fill[ink] (12.75,\y) circle[radius=0.07cm]; \else \draw[ink!50] (12.75,\y) circle[radius=0.07cm]; \fi
    \ifnum\inA=1 \fill[ink] (13.75,\y) circle[radius=0.07cm]; \else \draw[ink!50] (13.75,\y) circle[radius=0.07cm]; \fi
  }
\end{scope}
\fill[miss] (1.0,5.25) rectangle (2.0,6.05); \draw[ink!45,line width=0.3pt] (1.0,5.25) rectangle (2.0,6.05);
\node[anchor=west] at (2.2,5.65) {missing view};
\node at (8.3,5.65) {?};
\node[anchor=west] at (8.8,5.65) {unknown label};
\node[anchor=west] at (0.7,4.15) {$j$: candidate (A), \ $k$: selected (C)};
\node[anchor=west] at (0.7,2.75) {$R$: view of $j$ present, $Y_1$ known};
\node[anchor=west] at (0.7,1.35) {$A$: views of $j$ and $k$ present, $Y_1$ known};
\draw[panel] (17.6,11.5) rectangle (44.0,22.4);
\node[ttl] at (18.1,21.3) {(b) Co-observed evidence};
\begin{scope}[shift={(18.6,0)}]
  \node[anchor=west] at (-0.3,19.75) {relevance tile on $R$ ($N=5$)};
  \foreach \i in {0,1,2} \foreach \t in {0,1} \draw[ink!60,fill=vA!36] (\i*1.1,16.9+\t*1.1) rectangle (\i*1.1+1.1,18.0+\t*1.1);
  \node[anchor=west] at (3.6,18.0) {$X_j\times Y_1$};
  \node[anchor=west] at (-0.3,15.95) {conditional tile on $A$ ($N=3$)};
  \foreach \s in {0,1,2} \foreach \i in {0,1,2} \foreach \t in {0,1}
     \draw[ink!60,fill=vC!36] (\i*1.1+\s*3.9,13.1+\t*1.1) rectangle (\i*1.1+1.1+\s*3.9,14.2+\t*1.1);
  \node at (1.65,12.5) {$X_k=1$};
  \node at (5.55,12.5) {$X_k=2$};
  \node at (9.45,12.5) {$X_k=3$};
\end{scope}
\draw[flow] (30.5,16.6) -- (32.2,16.6);
\node[box,anchor=west,text width=3.05cm] (cal) at (32.5,16.6) {\textbf{Support calibration}\\[3pt]
  $\hat I-\dfrac{c\,\mathrm{df}}{N}$\\[2pt] ($c=\tfrac12$), clipped at 0\\[3pt] rates $r_{jl}$ and $g_{jl\mid k}$};
\draw[panel] (17.6,0) rectangle (44.0,10.5);
\node[ttl] at (18.1,9.4) {(c) Pattern-wise witness rule};
\node at (19.1,7.75) {\textcolor{vA}{A}};
\node at (20.1,7.75) {\textcolor{vB}{B}};
\node at (21.1,7.75) {\textcolor{vC}{C}};
\node[anchor=west] at (21.8,7.75) {$\hat\pi_m$};
\node[anchor=west] at (23.6,7.75) {term of $j$};
\foreach \a/\b/\c/\w/\row/\term in {1/1/1/2/0/{\textcolor{bad}{$\min\{r_{jl},\,g_{jl\mid k}\}$}},
                                    1/0/1/2/1/{\textcolor{bad}{$\min\{r_{jl},\,g_{jl\mid k}\}$}},
                                    1/1/0/1/2/{\textcolor{good}{$r_{jl}$ \ ($k$ absent)}},
                                    1/0/0/1/3/{\textcolor{good}{$r_{jl}$ \ ($k$ absent)}},
                                    0/1/1/2/4/{\textcolor{ink!60}{$0$ \ ($j$ absent)}}} {
  \pgfmathsetmacro{\y}{6.35-\row*1.25}
  \ifnum\a=1 \fill[vA!80] (18.7,\y-0.4) rectangle (19.5,\y+0.4); \else \fill[miss] (18.7,\y-0.4) rectangle (19.5,\y+0.4); \fi
  \ifnum\b=1 \fill[vB!80] (19.7,\y-0.4) rectangle (20.5,\y+0.4); \else \fill[miss] (19.7,\y-0.4) rectangle (20.5,\y+0.4); \fi
  \ifnum\c=1 \fill[vC!80] (20.7,\y-0.4) rectangle (21.5,\y+0.4); \else \fill[miss] (20.7,\y-0.4) rectangle (21.5,\y+0.4); \fi
  \node[anchor=west] at (21.8,\y) {$\w/8$};
  \node[anchor=west] at (23.6,\y) {\term};
}
\node[box,anchor=west,text width=3.9cm] (score) at (30.5,4.25) {$\displaystyle\mathrm{score}(j)=\sum_m\hat\pi_m\,\mathbf{1}[u(j)\in m]$\\[1pt]
  $\displaystyle\times\sum_l\min\Big\{r_{jl},\min_{k\in S\cap O_m}g_{jl\mid k}\Big\}$\\[4pt]
  redundancy is charged only where\\both views are present};
\draw[flow] (15.8,17.2) -- (17.6,17.2);
\draw[flow] (15.8,5.0) -- (17.6,5.0);
\draw[flow] (38.0,11.5) -- (38.0,10.5);
\end{tikzpicture}}
\caption{Overview of MOSAIC. (a) Training data with missing views (grey) and unknown labels (?). (b) Co-observed evidence: every contingency table pools the samples of all patterns that observe its variables; the relevance tile of feature $j$ and label $Y_1$ uses the rows marked in column $R$, the tile conditioned on a selected feature $k$ of another view the rows marked in column $A$, and a support calibration makes tiles of different support comparable. (c) Witness rule: the tiles are assembled into a score that sums over the availability patterns and charges redundancy only in the patterns where both views are present, here the first two for the candidate $j$ of view A and the selected feature $k$ of view C.}\label{fig:overview}
\end{figure*}
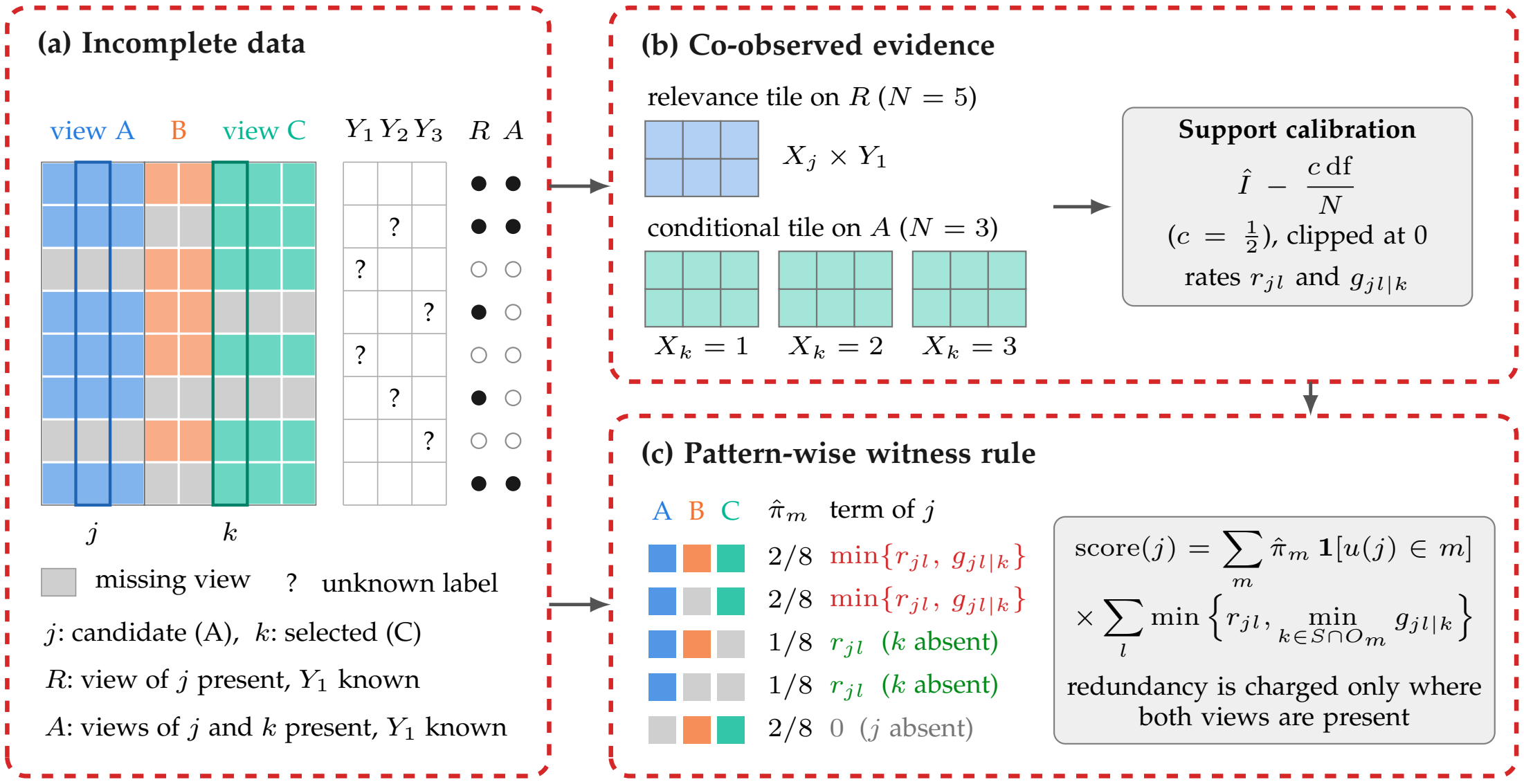

MOSAIC maximises the deployment objective Eq.~(\ref{eq:objective}) greedily (Fig.~\ref{fig:overview}). The method follows from the objective in three steps: bounding the terms of the gain Eq.~(\ref{eq:gain}) by tables of two features and one label gives the pattern-wise \emph{witness rule} (Section~\ref{sec:witness}); the terms of the rule fix the samples that estimate them, the \emph{co-observed evidence} of all patterns that observe their variables (Section~\ref{sec:evidence}); and a \emph{support calibration} puts the tables, which differ in support and size, on one scale (Section~\ref{sec:calibration}). We present the estimates first and the rule that assembles them last.

\subsection{Discretisation}
Every feature is discretised into at most $B$ equal-frequency bins fitted on its observed training values, without the labels. Because histogram-type descriptors often put a large mass on a single value, typically zero, we use tie-aware edges: a feature with at most $B$ distinct values keeps one bin per value; if at least a fraction $1/B$ of the observed values equals the minimum, the minimum forms its own bin and the remaining values are split into $B-1$ equal-frequency bins; the maximum is treated symmetrically; otherwise the usual equal-frequency edges are used. Missing entries stay missing.

\subsection{Co-observed evidence}\label{sec:evidence}
For a feature $j$ and a label $l$, let $R_{jl}=\{i: M_{i,u(j)}=1,\ \Omega_{il}=1\}$ be the samples on which the view of $j$ is present and label $l$ is known and, for a selected feature $k$, $A_{jkl}=\{i: M_{i,u(j)}=M_{i,u(k)}=1,\ \Omega_{il}=1\}$ those on which both views are present and the label is known; $N_{jl}=|R_{jl}|$ and $N_{jl\mid k}=|A_{jkl}|$ are their sizes. MOSAIC accumulates the contingency table of $(X_j,Y_l)$ over $R_{jl}$ and that of $(X_j,X_k,Y_l)$ over $A_{jkl}$, and measures the dependence in each by its \emph{evidence}, $\Lambda_{jl}=N_{jl}\,\hat I_{R_{jl}}(X_j;Y_l)$ and $\Lambda_{jl\mid k}=N_{jl\mid k}\,\hat I_{A_{jkl}}(X_j;Y_l\mid X_k)$, where $\hat I_R$ is the plug-in mutual information of the table accumulated over $R$. The evidence is the maximised log-likelihood ratio, in nats, of dependence against independence of $X_j$ and $Y_l$ (given $X_k$ in the second table).

Co-observed evidence pools the samples across the availability patterns: the support of a table is the union of all patterns that contain its views, so no sample needs to be complete, no value is imputed, and a table over two views draws on the share $\rho_{uv}$ of the samples on which both are present, not on the share of complete ones. Statistics computed on different subsets of the samples need not fit together; MOSAIC never assembles a quantity across subsets, because every term of its criterion is a functional of a single table.

Under Assumption~\ref{ass:mcar}, $R_{jl}$ and $A_{jkl}$ are functions of the masks, which are independent of the features and labels. Conditionally on the masks, the pairs $(X_{ij},Y_{il})$, $i\in R_{jl}$, are therefore $N_{jl}$ independent draws from the distribution of $(X_j,Y_l)$, and the triples $(X_{ij},X_{ik},Y_{il})$, $i\in A_{jkl}$, are $N_{jl\mid k}$ independent draws from that of $(X_j,X_k,Y_l)$, so that $\Lambda_{jl}/N_{jl}\to I(X_j;Y_l)$ and $\Lambda_{jl\mid k}/N_{jl\mid k}\to I(X_j;Y_l\mid X_k)$ almost surely as the supports grow. The evidence per sample of a co-observed table thus converges to a term of the deployment objective, whereas the same statistic computed after imputation differs from that term by the amounts of Proposition~\ref{prop:impute} at every sample size.

\subsection{Support calibration}\label{sec:calibration}
The tables that the criterion compares differ in support, because every pair of views has its own, and in size: a relevance table has $\mathrm{df}_{jl}$ degrees of freedom, the number of non-empty categories of $X_j$ minus one times that of $Y_l$ minus one, and a conditional table $\mathrm{df}_{jl\mid k}$, the sum of these products over the categories of $X_k$. Both enter the bias of the evidence.

\begin{lemma}[Bias of the evidence]\label{lem:bias}
Under Assumption~\ref{ass:mcar} and conditionally on the masks, if the joint distributions have full support, then, with the degrees of freedom of the population tables,
\begin{equation}\label{eq:bias}
E\,\Lambda_{jl}=N_{jl}\,I(X_j;Y_l)+\tfrac12\,\mathrm{df}_{jl}+O\big(N_{jl}^{-1}\big),
\end{equation}
and the same holds for $\Lambda_{jl\mid k}$ with $N_{jl\mid k}$, $I(X_j;Y_l\mid X_k)$ and $\mathrm{df}_{jl\mid k}$.
\end{lemma}

In evidence, the first-order bias of a table is half its number of degrees of freedom whatever its support; per sample it is $\mathrm{df}/(2N)$. With complete data all tables of a kind share one support, and the bias shifts all candidates with equally many categories alike. With missing views the rates of the tables observed least often are inflated most, and inside the criterion a relevance table competes with conditional tables that have up to $B$ times its degrees of freedom on a fraction of its samples. MOSAIC therefore calibrates every table by its own size and support:
\begin{align}
r_{jl}&=\max\Big\{\frac{\Lambda_{jl}-c\,\mathrm{df}_{jl}}{N_{jl}},\ 0\Big\},\label{eq:relevance-rate}\\
g_{jl\mid k}&=\max\Big\{\frac{\Lambda_{jl\mid k}-c\,\mathrm{df}_{jl\mid k}}{N_{jl\mid k}},\ 0\Big\},\label{eq:conditional-rate}
\end{align}
with the degrees of freedom of the observed tables. The correction strength $c\ge0$ indexes a family of estimates: $c=0$ is the plug-in estimate, $c=\tfrac12$ removes the first-order bias at every support, so that the data, not the supports, decide the comparisons inside the criterion, and larger values are more conservative. The clipping at zero applies one test of independence to every table: twice the evidence of (conditionally) independent variables is asymptotically chi-square with $\mathrm{df}$ degrees of freedom whatever the support, so with $c=\tfrac12$ a table counts only if its evidence exceeds $\mathrm{df}/2$ nats, the asymptotic mean of the evidence of independent variables. MOSAIC uses $c=\tfrac12$; Section~\ref{sec:sensitivity} varies $c$ from 0 to 2.

\subsection{The pattern-wise witness rule}\label{sec:witness}
By Proposition~\ref{prop:decomp}(ii), under Assumption~\ref{ass:mcar} the gain of adding a candidate $j$ to the selected set $S$ receives, from every pattern $m$ that contains the view of $j$ and for every label, the term $I(Y_l;X_j\mid X_{S\cap O_m})$, which involves all selected features present in $m$. We bound it by tables of two features and one label. For $k\in S\cap O_m$, let $W$ collect the other selected features present in $m$; expanding $I(X_j;Y_l,W\mid X_k)$ by the chain rule in both orders gives
\begin{multline}\label{eq:witness-identity}
I\big(Y_l;X_j\mid X_{S\cap O_m}\big)=I(Y_l;X_j\mid X_k)\\-\big[I(X_j;W\mid X_k)-I(X_j;W\mid X_k,Y_l)\big],
\end{multline}
and the same expansion without $X_k$ gives $I(Y_l;X_j\mid X_{S\cap O_m})=I(Y_l;X_j)-[I(X_j;X_{S\cap O_m})-I(X_j;X_{S\cap O_m}\mid Y_l)]$. The brackets are non-negative unless the label creates dependence between the candidate and the selected features, as when two features inform about a label only jointly; low-order criteria rest on independence assumptions of this kind \cite{brown2012}.

\begin{proposition}[Witness bound]\label{prop:witness}
Let Assumption~\ref{ass:mcar} hold, let $j\notin S$, and let the brackets above be non-negative for every label, every pattern $m$ with $u(j)\in m$ and $\pi_m>0$, and every $k\in S\cap O_m$, as they are when the features are conditionally independent given each label. Then
\begin{multline}\label{eq:witness-bound}
G(j\mid S)\ \le\ \sigma(j\mid S):=\sum_{m}\pi_m\,\mathbf{1}[u(j)\in m]\\ \times\sum_{l=1}^{q}\min\Big\{I(Y_l;X_j),\ \min_{k\in S\cap O_m}I(Y_l;X_j\mid X_k)\Big\},
\end{multline}
where the minimum over an empty set is $+\infty$: in every pattern, $\sigma$ takes the tightest bound that a single present feature gives.
\end{proposition}

We call the feature that attains the inner minimum the \emph{witness} of the candidate in pattern $m$. Only a selected feature that is present can be a witness: the witness changes with the pattern, and where no selected feature is present the candidate keeps its full relevance. MOSAIC scores a candidate by Eq.~(\ref{eq:witness-bound}), with the calibrated rates in place of the informations and the frequencies $\hat\pi_m$ of the patterns among the training samples in place of $\pi_m$:
\begin{multline}\label{eq:score}
\mathrm{score}(j\mid S)=\sum_{m}\hat\pi_m\,\mathbf{1}[u(j)\in m]\\ \times\sum_{l=1}^{q}\min\Big\{r_{jl},\ \min_{k\in S:\ u(k)\in m}g_{jl\mid k}\Big\}.
\end{multline}
It adds the candidate with the largest score and repeats until $K$ features are selected (Algorithm~\ref{alg:mosaic}).

Taking the minimum within each pattern, over the selected features present in it, has three consequences that a minimum over the whole selected set does not have: a candidate counts only in the patterns that contain its view; its witness is confined to the features present, so a cross-view copy keeps its value as insurance (Corollary~\ref{cor:insurance}) while a same-view copy is worthless; and a table is charged only in the patterns whose samples it pools, so the tables that rest on the fewest samples weigh the least. Every label is estimated on its own known entries, so no label is reweighted by its annotation rate (Proposition~\ref{prop:labels}).

To measure what confining the witness to the features present is worth, let
\begin{multline*}
\sigma_{\mathrm{all}}(j\mid S)=\rho_{u(j)}\\ \times\sum_{l=1}^{q}\min\Big\{I(Y_l;X_j),\ \min_{k\in S}I(Y_l;X_j\mid X_k)\Big\}
\end{multline*}
keep the pattern weights but let every selected feature act as a witness in every pattern, as the first variant of the co-occurrence experiment in Section~\ref{sec:cooccur} does.

\begin{proposition}[Exact cases and the cost of absent witnesses]\label{prop:score}
Let Assumption~\ref{ass:mcar} hold and let $j$ be a candidate of view $b$.
\begin{enumerate}[label=(\roman*),wide=0pt,itemsep=0pt,topsep=2pt]
\item If $S=\{k\}$ with $u(k)=a\neq b$ and $I(Y_l;X_j\mid X_k)\le I(Y_l;X_j)$ for every label, then $\sigma(j\mid S)=G(j\mid S)$ and
\begin{multline}\label{eq:redall-loss}
G(j\mid S)-\sigma_{\mathrm{all}}(j\mid S)\\=(\rho_b-\rho_{ab})\sum_l\big[I(Y_l;X_j)-I(Y_l;X_j\mid X_k)\big]\ge0 .
\end{multline}
\item If $X_j$ is a function of $X_k$ for every $k\in S\neq\emptyset$, then $\sigma(j\mid S)=G(j\mid S)$, given by Eq.~(\ref{eq:copy}), whereas $\sigma_{\mathrm{all}}(j\mid S)=0$.
\item Let views $a$ and $b$ have the same availability $\rho$ and co-availability $\rho_{ab}=\rho\gamma$. Let $k$ be a selected feature of view $a$, $j$ a feature of view $b$ with $X_j=X_k$, and $k'$ a further feature of view $a$ with $I(Y_l;X_{k'}\mid X_k)\le I(Y_l;X_{k'})$ for every label. Write $I_k=\sum_lI(Y_l;X_k)$ and $g=\sum_lI(Y_l;X_{k'}\mid X_k)$. Then
\begin{equation}\label{eq:cooccur}
J(\{k,j\})-J(\{k,k'\})=\rho\,\big[(1-\gamma)\,I_k-g\big],
\end{equation}
and $\sigma(j\mid\{k\})=\rho(1-\gamma)I_k$, $\sigma(k'\mid\{k\})=\rho g$. Between $j$ and $k'$, MOSAIC therefore adds the feature with the larger deployment objective. The score $\sigma_{\mathrm{all}}$ adds $k'$ whenever $g>0$ and loses
\begin{equation}\label{eq:cooccur-loss}
\rho\,\big[(1-\gamma)\,I_k-g\big]_+
\end{equation}
of deployment information, an amount that decreases linearly in $\gamma$, is zero for $\gamma\ge1-g/I_k$ and in particular when the views are always present together.
\end{enumerate}
\end{proposition}

Letting absent features act as witnesses therefore underestimates the gain of a redundant cross-view candidate by its redundancy times the probability $\rho_b-\rho_{ab}$ that its view is present without the view of the selected feature, and it gives a cross-view copy no value at all; unlike $\sigma$, $\sigma_{\mathrm{all}}$ is not an upper bound of the gain. Part (iii) describes the setting of the co-occurrence experiment of Section~\ref{sec:cooccur}.

The minimum over the selected features of a pattern is the minimum over the present views of a per-view minimum. MOSAIC therefore keeps, for every candidate $j$, view $v$ and label $l$, the value $\mu_{jvl}=\min_{k\in S,\,u(k)=v}g_{jl\mid k}$, and updates only the entries of the view of the newly selected feature.

\begin{algorithm}[t]
\caption{MOSAIC}\label{alg:mosaic}
\begin{algorithmic}[1]
\Require discretised features with missing entries, view masks $M$, labels with mask $\Omega$, budget $K$, correction strength $c=\tfrac12$
\State compute $r_{jl}$ for all features and labels by Eq.~(\ref{eq:relevance-rate}); pattern frequencies $\hat\pi_m$
\State $S\gets\emptyset$; $\mu_{jvl}\gets+\infty$ for all $j,v,l$
\For{$t=1,\dots,K$}
  \State compute $\mathrm{score}(j\mid S)$ for all $j\notin S$ by Eq.~(\ref{eq:score}), with $\min_{v\in m}\mu_{jvl}$ as the inner minimum
  \State $s\gets\arg\max_{j\notin S}\mathrm{score}(j)$; $S\gets S\cup\{s\}$
  \State compute $g_{jl\mid s}$ for all $j,l$ by Eq.~(\ref{eq:conditional-rate}) (one matrix product)
  \State $\mu_{j,u(s),l}\gets\min\{\mu_{j,u(s),l},\ g_{jl\mid s}\}$ for all $j,l$
\EndFor
\State \Return the selected features in the order of selection
\end{algorithmic}
\end{algorithm}

\subsection{Finite-sample guarantee}\label{sec:guarantee}
Let $j_1^*,\dots,j_K^*$ be the greedy sequence of the population score $\sigma$, with $S_t^*=\{j_1^*,\dots,j_t^*\}$, and let
\[
\Delta=\min_{1\le t\le K}\Big[\sigma\big(j_t^*\mid S_{t-1}^*\big)-\max_{j\notin S_t^*}\sigma\big(j\mid S_{t-1}^*\big)\Big]
\]
be its margin, the smallest gap between the selected candidate and the best other one. We assume $\Delta>0$, that is, the population sequence is unique. The following theorem states when MOSAIC recovers this sequence from incomplete data.

\begin{theorem}[Recovery of the population selection]\label{thm:recovery}
Let Assumption~\ref{ass:mcar} hold, let the discretisation be fixed, and condition on the view and label masks. Let $N_{\min}\ge3$ be the smallest support among the tables $R_{jl}$ ($j\le d$, $l\le q$) and $A_{jkl}$ ($j\le d$, $l\le q$, $k\in S_{K-1}^*$), let $H_Y=\sum_lH(Y_l)$ and $C_B=2B^2+B-2+cB(B-1)$. For every $\delta\in(0,1)$, if
\begin{equation}\label{eq:recovery}
\begin{split}&q\left[4\big(1+\log N_{\min}\big)\sqrt{\frac{\log(2dqK/\delta)}{2N_{\min}}}+\frac{C_B}{N_{\min}}\right]\\&\qquad+H_Y\,\lVert\hat\pi-\pi\rVert_1<\frac{\Delta}{2},\end{split}
\end{equation}
then with probability at least $1-\delta$ MOSAIC selects $j_1^*,\dots,j_K^*$, in this order.
\end{theorem}

\begin{corollary}[Sample size]\label{cor:samplesize}
Let Assumption~\ref{ass:mcar} hold, let $\eta=\min_{u,v,l}P(M_u=M_v=1,\ \Omega_l=1)$ over views $u,v$, possibly equal, and labels $l$, and let $P$ be the number of patterns with $\pi_m>0$. If $n\eta\ge6$ and
\begin{equation}\label{eq:samplesize}
\begin{split}&q\left[4(1+\log n)\sqrt{\frac{\log(2dqK/\delta)}{n\eta}}+\frac{2C_B}{n\eta}\right]\\&\quad+H_Y\left[\sqrt{\frac{P-1}{n}}+\sqrt{\frac{2\log(1/\delta')}{n}}\right]<\frac{\Delta}{2},\end{split}
\end{equation}
then MOSAIC selects $j_1^*,\dots,j_K^*$ with probability at least $1-\delta-\delta'-V^2q\exp(-n\eta/8)$.
\end{corollary}

The data enter the guarantee through $n\eta$, the expected size of the smallest co-observed table, and through the estimate of the pattern distribution. For complete-case selection, which estimates every term on the samples with all views present, the same argument gives Eq.~(\ref{eq:samplesize}) with $\eta$ replaced by $\eta_{\mathrm{cc}}=\min_lP(M_1=\dots=M_V=1,\ \Omega_l=1)$. For six views that are each present independently with probability one half and labels known with probability one half, $\eta=1/8$ and $\eta_{\mathrm{cc}}=1/128$, so the smallest table of MOSAIC is expected to be sixteen times larger. Recovery thus depends on $n\eta$ and not on $n\eta_{\mathrm{cc}}$, which Section~\ref{sec:synthetic} tests directly. The guarantee concerns the sequence of the pattern-wise score, which bounds the deployment gain under the condition of Proposition~\ref{prop:witness}, equals it in the cases of Proposition~\ref{prop:score}, and attains 99.9\% of the optimal deployment information on random models without synergy (Table~S25).

\subsection{Complexity}\label{sec:complexity}
All tables of all candidates and labels are obtained from matrix products of the one-hot coding of the features with the indicators of the known labels, in which the co-observed supports arise without any bookkeeping (Section~S2 of the supplementary material). One greedy step costs $O(ndqB^2)$ for the count products, $O(dqB^2)$ for the entropies of the tables and $O(PVdq)$ for the scores, where $P\le\min(n,2^V-1)$ is the number of patterns that occur, so the whole selection costs $O(Kndq B^2+KPVdq)$, with memory $O(ndB+dVq)$. The cost is linear in the number of samples (Section~\ref{sec:runtime}); MOSAIC builds no sample graph and solves no optimisation problem. Its two parameters, the number of bins $B=3$, as is common for information-theoretic selectors \cite{zhang2021dcr,han2024rrfs}, and the correction strength $c=\tfrac12$, are fixed in all experiments (Section~\ref{sec:sensitivity}).

\section{Experiments}\label{sec:experiments}

\subsection{Data sets}
We use 13 multi-view multi-label data sets in two groups (Table~\ref{tab:datasets}). The first group contains the five multi-view sets of Han et al.\ \cite{han2024rrfs}, whose image sets were prepared by Zhang et al.\ \cite{zhang2020msfs}: VOC07 \cite{everingham2010voc} and MIRFlickr \cite{huiskes2008mirflickr} with three image descriptors \cite{guillaumin2010multimodal}, the NUS-WIDE subsets SCENE-MV and OBJECT \cite{chua2009nuswide} with five, and Yeast-MV with gene-expression and phylogenetic-profile features. It also contains three benchmarks of the Mulan repository \cite{tsoumakas2011mulan} whose attribute names document groups of features: Emotions-MV (timbre and rhythm features), Birds-MV (audio statistical spectrum descriptors and segment features) and CAL500-MV (52 cepstral and 16 spectral-shape statistics). The second group consists of the six-view benchmarks of incomplete multi-view multi-label classification \cite{tan2018imvwl,liu2023dicnet}: Corel5k, Pascal07, ESPGame, IAPRTC12 and MIRFlickr (MIRFlickr6 below). In every view of these five sets we keep the 300 features with the largest variance over all samples (all 100 of the smallest view), a label-free step that is the same for all methods and leaves 1600 candidate features. Constant features and labels with fewer than five positive or five negative samples are removed. VOC07 and MIRFlickr share part of their images and two of their views with Pascal07 and MIRFlickr6.

\begin{table}[t]
\centering\footnotesize
\caption{Data sets: samples $n$, candidate features $d$, views $V$, features per view, labels $q$ and label cardinality (average number of labels per sample).}\label{tab:datasets}
\begin{adjustbox}{max width=\linewidth}\setlength{\tabcolsep}{3.5pt}\begin{tabular}{lrrrlrr}
\toprule
Data set & $n$ & $d$ & $V$ & Features per view & $q$ & Card. \\
\midrule
Birds-MV & 645 & 260 & 2 & 153/107 & 19 & 1.01 \\
CAL500-MV & 502 & 68 & 2 & 52/16 & 174 & 26.04 \\
Emotions-MV & 593 & 72 & 2 & 64/8 & 6 & 1.87 \\
MIRFlickr & 4053 & 712 & 3 & 100/512/100 & 38 & 9.11 \\
OBJECT & 6047 & 634 & 5 & 64/225/144/73/128 & 31 & 2.03 \\
SCENE-MV & 4400 & 634 & 5 & 64/225/144/73/128 & 31 & 6.49 \\
VOC07 & 3817 & 712 & 3 & 100/512/100 & 20 & 2.21 \\
Yeast-MV & 2417 & 103 & 2 & 79/24 & 14 & 4.24 \\
\midrule
Corel5k & 4999 & 1600 & 6 & 100/300/300/300/300/300 & 247 & 3.39 \\
Pascal07 & 9963 & 1600 & 6 & 100/300/300/300/300/300 & 20 & 1.47 \\
ESPGame & 20770 & 1600 & 6 & 100/300/300/300/300/300 & 268 & 4.69 \\
IAPRTC12 & 19627 & 1600 & 6 & 100/300/300/300/300/300 & 291 & 5.72 \\
MIRFlickr6 & 25000 & 1600 & 6 & 100/300/300/300/300/300 & 38 & 4.72 \\
\bottomrule
\end{tabular}\end{adjustbox}

\end{table}

\subsection{Missingness protocols}
Each data set is split into five folds by iterative stratification \cite{sechidis2011}; three folds serve in turn as test sets and the remaining samples as training sets. Missing views are generated by two mechanisms. Under \emph{standard missingness}, the protocol of incomplete multi-view classification, every view of every sample is present independently with probability 0.5. Under \emph{unequal availability}, the views have availabilities equally spaced from 0.95 down to 0.15. On the eight sets of the first group, every cyclic assignment of these availabilities to the views is run, so that every view takes every availability; on the six-view sets the assignment is a random permutation per fold. In both mechanisms a sample that loses all views gets one view back at random. Half of the training label entries are hidden independently, and labels without a known positive and a known negative training sample are dropped. Test samples are evaluated in two ways: with views missing by the same mechanism (\emph{incomplete test}) and with all views present (\emph{complete test}). This gives four scenarios; all methods receive the same masks.

\subsection{Compared methods}
We compare MOSAIC with nine methods published from 2023 to 2026, six of them in 2025 or 2026: STFS \cite{gao2023stfs}, RRFS \cite{han2024rrfs}, DHLI \cite{hao2024hybrid}, LSRIFS \cite{han2025lsrifs}, UGRFS \cite{hao2025ugrfs}, EF2FS \cite{hao2025embedded}, TIME-FS \cite{huang2025timefs}, TERUIMUFS \cite{yang2025tensor} and CIRFS \cite{liu2026cirfs}. They cover the three families of Section~\ref{sec:related}: multi-label information-theoretic filters (STFS, LSRIFS, CIRFS), multi-view multi-label methods (RRFS, DHLI, UGRFS, EF2FS) and incomplete multi-view methods (TIME-FS, TERUIMUFS). The supervised competitors require complete views and complete labels; as in the comparisons of TIME-FS \cite{huang2025timefs}, they are run on the training features with every missing entry replaced by the mean of the observed values of its feature. TIME-FS and TERUIMUFS use only the observed views, as designed. Parameters are treated alike on both sides: STFS, RRFS and LSRIFS have none, the other six competitors run with the settings recommended by their authors in their papers or released code, and MOSAIC runs with one fixed setting, $B=3$ and $c=\tfrac12$, on every data set and is never tuned. A stronger imputation is examined in Section~\ref{sec:main}; implementation details are in Section~S3 of the supplementary material.

\subsection{Evaluation}
Every method ranks $K_{\max}$ features. On the eight sets of the first group, $K_{\max}$ is the larger of $\lceil 0.2d\rceil$ and $\min(d,10)$, and the classifier is trained on the top 20\%, 40\%, \dots, 100\% of the ranking; on the six-view sets $K_{\max}=200$ and the subset sizes are 40, 80, \dots, 200. The classifier is ML-kNN \cite{zhang2007mlknn} with $k=10$ and smoothing 1, trained on the selected features of the mean-imputed training data; the statistics of every label are taken from its known training entries only. The classifier, its input and the test data are identical for all methods, so the methods differ only in the features they select. The classifier does not use the mask, so the comparison does not rest on a mask-aware model; a mask-aware one is examined below. We report nine metrics: Hamming loss (HL), ranking loss (RL), coverage (CV), average precision (AP), one-error (OE), micro- and macro-averaged F1 (MiF1, MaF1), macro-averaged AUC (MaAUC) and the mean AUC of the 10\% labels with the lowest AUC (TailAUC). RL, CV, AP, OE, MaAUC and TailAUC are ranking-based; HL, MiF1 and MaF1 are threshold-based. The value of a method on a data set is the metric averaged over the subset sizes, folds and availability assignments. Methods are ranked on every combination of data set and metric, and the ranks are averaged over the 13 data sets. We apply the Friedman test with the Iman--Davenport correction, the Bonferroni--Dunn test with MOSAIC as the control and the Nemenyi test for all pairs \cite{demsar2006}, and the two-sided Wilcoxon signed-rank test over the 13 data sets, applied to the per-data-set average ranks over the nine metrics, with Holm's correction over the nine competitors; all Wilcoxon $p$-values are exact. The effect size is the mean difference in average rank over the data sets with its 95\% $t$-interval, and the significance level is 0.05.

\subsection{Main results}\label{sec:main}

\begin{table}[t]
\centering\footnotesize
\caption{Average rank over the 13 data sets and the nine metrics (10 methods; lower is better). The nine competitors, all published from 2023 to 2026, are listed by year. Best in bold, second best underlined.}\label{tab:main}
\begin{adjustbox}{max width=\linewidth}\setlength{\tabcolsep}{3.5pt}\begin{tabular}{llcccc}
\toprule
 & & \multicolumn{2}{c}{Standard missingness} & \multicolumn{2}{c}{Unequal availability} \\
\cmidrule(lr){3-4}\cmidrule(lr){5-6}
Method & Year & Inc.\ test & Comp.\ test & Inc.\ test & Comp.\ test \\
\midrule
MOSAIC & -- & \textbf{2.47} & \textbf{2.52} & \textbf{1.89} & \textbf{2.16} \\
\midrule
STFS~\cite{gao2023stfs} & 2023 & 5.94 & 5.76 & 5.88 & 5.69 \\
RRFS~\cite{han2024rrfs} & 2024 & \underline{3.88} & 3.83 & 3.75 & \underline{3.33} \\
DHLI~\cite{hao2024hybrid} & 2024 & 8.97 & 8.98 & 8.28 & 8.74 \\
LSRIFS~\cite{han2025lsrifs} & 2025 & 5.49 & 6.03 & 5.76 & 5.67 \\
UGRFS~\cite{hao2025ugrfs} & 2025 & 5.22 & 5.60 & 4.70 & 4.89 \\
EF2FS~\cite{hao2025embedded} & 2025 & 4.24 & 4.14 & 4.19 & 4.29 \\
TIME-FS~\cite{huang2025timefs} & 2025 & 7.79 & 7.48 & 8.13 & 7.95 \\
TERUIMUFS~\cite{yang2025tensor} & 2025 & 6.79 & 6.95 & 8.78 & 8.70 \\
CIRFS~\cite{liu2026cirfs} & 2026 & 4.20 & \underline{3.72} & \underline{3.64} & 3.58 \\
\bottomrule
\end{tabular}\end{adjustbox}

\end{table}

Table~\ref{tab:main} gives the average ranks over all nine metrics. MOSAIC has the best average rank in all four scenarios, 2.47 and 2.52 under standard missingness and 1.89 and 2.16 under unequal availability, ahead of the strongest competitor by 1.17 to 1.75 rank positions. The strongest competitors are four supervised methods run on imputed data: RRFS, CIRFS, EF2FS and UGRFS. The incomplete multi-view methods TIME-FS and TERUIMUFS, which read only the observed views but cannot use the labels, rank eighth to tenth: handling missing views does not make up for ignoring the labels.

The result holds for both kinds of metric: MOSAIC ranks first in all four scenarios over the six ranking-based metrics (2.22, 2.42, 1.87, 2.15) and over the three threshold-based metrics (2.97, 2.72, 1.92, 2.18; Tables~S1 and~S2 in the supplementary material). Across the 36 combinations of metric and scenario, MOSAIC has the best average rank on 34 (Table~\ref{tab:permetric}; Fig.~S1 shows all ten methods); on the remaining two, both with complete test views, it is second. The Friedman test rejects the hypothesis of equal performance on every metric in every scenario. On RL, CV, AP and MaAUC, the Bonferroni--Dunn test finds MOSAIC significantly better than five to seven of the nine competitors in every scenario, and on no metric is any competitor significantly better than MOSAIC. On average precision MOSAIC has the best average rank in every scenario (1.31, 1.38, 1.23 and 1.54), and the Nemenyi test separates it from 6, 6, 5 and 5 of the nine competitors (critical-difference diagrams in Fig.~S2). With 13 data sets and ten methods these rank tests separate only methods that lie far apart (the critical difference of the Bonferroni--Dunn test is 3.29 rank positions); the paired tests below compare MOSAIC with each competitor directly.

\begin{table}[t]
\centering\footnotesize
\caption{Average rank of MOSAIC among the 10 methods on every metric, with incomplete (inc.) and complete (comp.) test views (place in parentheses where it is not first).}\label{tab:permetric}
\begin{adjustbox}{max width=\linewidth}\setlength{\tabcolsep}{3.5pt}\begin{tabular}{lccccccccc}
\toprule
Setting & HL & RL & CV & AP & OE & MiF1 & MaF1 & MaAUC & TailAUC \\
\midrule
Standard, inc. & \textbf{2.92} & \textbf{1.62} & \textbf{2.00} & \textbf{1.31} & \textbf{3.00} & \textbf{3.15} & \textbf{2.85} & \textbf{1.46} & \textbf{3.92} \\
Standard, comp. & \textbf{2.38} & \textbf{1.46} & \textbf{2.31} & \textbf{1.38} & 4.08 (2) & \textbf{2.92} & \textbf{2.85} & \textbf{2.08} & \textbf{3.23} \\
Unequal, inc. & \textbf{1.77} & \textbf{1.38} & \textbf{1.69} & \textbf{1.23} & \textbf{2.85} & \textbf{2.08} & \textbf{1.92} & \textbf{1.38} & \textbf{2.69} \\
Unequal, comp. & \textbf{1.85} & \textbf{1.69} & \textbf{1.69} & \textbf{1.54} & \textbf{3.31} & \textbf{2.46} & \textbf{2.23} & \textbf{1.46} & 3.23 (2) \\
\bottomrule
\end{tabular}\end{adjustbox}

\end{table}

\begin{table*}[t]
\centering\footnotesize
\caption{Average precision (\%) per data set under standard missingness with incomplete test views (mean over the folds and availability assignments, best in bold; the standard deviations are given in the supplementary material). Last rows: average rank, and normalised score, the mean over the data sets of the value rescaled to the range of the ten methods (0 for the worst and 1 for the best method of a data set).}\label{tab:ap}
\begin{adjustbox}{max width=\linewidth}\begin{tabular}{lcccccccccc}
\toprule
Data set & MOSAIC & STFS & RRFS & DHLI & LSRIFS & UGRFS & EF2FS & TIME-FS & TERUIMUFS & CIRFS \\
\midrule
Birds-MV & \textbf{46.9} & 44.7 & 43.6 & 40.6 & 41.2 & 44.4 & 45.8 & 44.2 & 44.4 & 44.3 \\
CAL500-MV & 48.0 & 47.9 & \textbf{48.1} & 47.3 & 48.0 & 47.5 & 48.0 & 47.8 & 47.6 & 47.9 \\
Emotions-MV & \textbf{66.8} & 66.7 & 66.4 & 60.1 & 64.4 & 65.1 & 64.5 & 60.8 & 60.3 & 65.5 \\
MIRFlickr & \textbf{70.3} & 69.8 & 70.1 & 69.0 & 70.0 & 69.2 & 69.8 & 69.5 & 69.5 & 69.9 \\
OBJECT & \textbf{52.0} & 48.6 & 50.9 & 45.5 & 50.3 & 50.9 & 50.3 & 42.2 & 48.1 & 51.2 \\
SCENE-MV & \textbf{82.4} & 81.8 & 82.2 & 81.3 & 81.9 & 81.9 & 82.0 & 80.9 & 81.7 & 82.2 \\
VOC07 & \textbf{63.2} & 61.7 & 62.8 & 61.4 & 62.5 & 62.3 & 62.2 & 61.2 & 61.3 & 62.6 \\
Yeast-MV & 71.3 & 71.1 & 71.1 & 70.5 & 70.8 & 71.0 & \textbf{71.3} & 70.3 & 71.0 & 71.2 \\
\midrule
Corel5k & \textbf{25.7} & 23.3 & 24.4 & 23.4 & 25.0 & 25.5 & 24.6 & 22.7 & 24.1 & 24.5 \\
Pascal07 & \textbf{45.8} & 44.8 & 45.4 & 43.1 & 44.3 & 44.2 & 45.5 & 44.7 & 44.9 & 45.2 \\
ESPGame & 20.3 & 19.6 & 20.0 & 20.0 & 20.0 & \textbf{20.4} & 20.0 & 19.9 & 20.2 & 19.9 \\
IAPRTC12 & \textbf{22.3} & 21.4 & 22.0 & 20.3 & 21.3 & 21.4 & 22.2 & 21.1 & 21.0 & 22.0 \\
MIRFlickr6 & 49.4 & 47.5 & 48.3 & 47.0 & 49.2 & 49.1 & \textbf{49.6} & 47.0 & 48.0 & 48.6 \\
\midrule
Avg. rank & \textbf{1.31} & 6.23 & 3.92 & 9.15 & 5.62 & 5.31 & 3.62 & 8.69 & 6.92 & 4.23 \\
Norm. score & \textbf{0.98} & 0.54 & 0.77 & 0.12 & 0.63 & 0.65 & 0.78 & 0.23 & 0.46 & 0.73 \\
\bottomrule
\end{tabular}\end{adjustbox}

\end{table*}

Table~\ref{tab:ap} gives the average precision itself for the first scenario; the other scenarios and the macro-averaged AUC are reported per data set in the supplementary material. MOSAIC has the highest average precision on 9 of the 13 data sets and by far the best average rank, 1.31 against 3.62 for EF2FS, the best competitor on this metric. Against each of the nine competitors MOSAIC has the higher average precision on 11 to 13 of the 13 data sets. On the scale of each data set, with 0 for the worst and 1 for the best of the ten methods, MOSAIC has a mean score of 0.98, against 0.78 for EF2FS. The 95\% confidence intervals of its mean differences in average precision to all nine competitors exclude zero in all four scenarios. In percentage points the differences are 0.7 for the three strongest competitors, EF2FS, RRFS and CIRFS, and 0.9 to 2.7 for the other six, on data sets on which the best and the worst of the ten methods lie 3.1 points apart on average: all methods feed the same classifier and differ only in the features they select. Measured in features the lead is larger. With every ranking evaluated at ten numbers of features, 10\% to 100\% of the budget (Figs.~S3 and~S4, Table~S12), MOSAIC with incomplete test views reaches the average precision that EF2FS, RRFS and CIRFS attain with the full budget at a median of 36\%, 53\% and 44\% of the budget (38\%, 34\% and 34\% under unequal availability), whereas each of them reaches that of MOSAIC on at most 4 of the 13 data sets, and MOSAIC is the best of the 10 methods in 76 of the $13\times10=130$ combinations under standard missingness and in 86 under unequal availability. Job by job, with incomplete test views, MOSAIC has the higher average precision than each competitor on 77\% to 98\% of the 126 jobs (Tables~S23 and~S24).

\begin{table}[t]
\centering\footnotesize
\caption{MOSAIC against each competitor: number of data sets on which MOSAIC has the better / worse average rank over the nine metrics and, in parentheses, the $p$-value of the two-sided Wilcoxon signed-rank test over the 13 data sets, Holm-adjusted over the nine competitors (bold: significant at 0.05). Effect sizes with confidence intervals are given in Table~S3.}\label{tab:wilcoxon}
\begin{adjustbox}{max width=\linewidth}\setlength{\tabcolsep}{3.5pt}\begin{tabular}{lcccc}
\toprule
 & \multicolumn{2}{c}{Standard} & \multicolumn{2}{c}{Unequal} \\
\cmidrule(lr){2-3}\cmidrule(lr){4-5}
MOSAIC vs. & Inc.\ test & Comp.\ test & Inc.\ test & Comp.\ test \\
\midrule
STFS & \textbf{12/1 (0.003)} & \textbf{12/1 (0.003)} & \textbf{13/0 (0.002)} & \textbf{13/0 (0.002)} \\
RRFS & \textbf{10/3 (0.020)} & \textbf{11/2 (0.027)} & \textbf{12/1 (0.002)} & \textbf{10/3 (0.031)} \\
DHLI & \textbf{13/0 (0.002)} & \textbf{13/0 (0.002)} & \textbf{13/0 (0.002)} & \textbf{13/0 (0.002)} \\
LSRIFS & \textbf{12/1 (0.003)} & \textbf{13/0 (0.002)} & \textbf{13/0 (0.002)} & \textbf{12/1 (0.002)} \\
UGRFS & \textbf{12/1 (0.003)} & \textbf{13/0 (0.002)} & \textbf{12/1 (0.002)} & \textbf{12/1 (0.003)} \\
EF2FS & \textbf{9/4 (0.020)} & \textbf{10/3 (0.027)} & \textbf{12/1 (0.002)} & \textbf{11/2 (0.018)} \\
TIME-FS & \textbf{13/0 (0.002)} & \textbf{13/0 (0.002)} & \textbf{13/0 (0.002)} & \textbf{13/0 (0.002)} \\
TERUIMUFS & \textbf{13/0 (0.002)} & \textbf{13/0 (0.002)} & \textbf{13/0 (0.002)} & \textbf{13/0 (0.002)} \\
CIRFS & \textbf{12/1 (0.003)} & \textbf{10/3 (0.010)} & \textbf{13/0 (0.002)} & \textbf{11/2 (0.022)} \\
\bottomrule
\end{tabular}\end{adjustbox}

\end{table}

Table~\ref{tab:wilcoxon} compares MOSAIC with each competitor data set by data set. In every scenario MOSAIC has a better average rank than every competitor on at least 9 of the 13 data sets, and on all 13 against DHLI, TIME-FS and TERUIMUFS. Over the nine metrics, MOSAIC is significantly better than all nine competitors in all four scenarios (Holm-adjusted $p\le0.031$). Averaged over the data sets, it is ahead of a competitor by 1.17 (RRFS, unequal availability, complete test views) to 6.89 (TERUIMUFS, unequal availability, incomplete test views) rank positions, and 35 of the 36 confidence intervals exclude zero (Table~S3). The same test applied to the values of average precision or of ranking loss instead of the ranks gives the same result. Over the six ranking-based metrics MOSAIC is significantly better than all nine competitors in three scenarios and than seven in the fourth, where CIRFS and RRFS have $p=0.084$ and $p=0.092$. Nor does the lead depend on whose benchmarks are used: on the five multi-view sets that come from the authors of RRFS \cite{han2024rrfs}, MOSAIC ranks first in all four scenarios, with average ranks of 2.09, 2.13, 1.82 and 1.87 against 3.44, 3.62, 2.80 and 2.71 for RRFS. MOSAIC ranks first among the 10 methods on 4, 7, 10 and 8 of the 13 data sets in the four scenarios; in the other 23 cases it is second in 15 and third in 7. On the two largest six-view sets, EF2FS leads on MIRFlickr6 in all four scenarios and RRFS on ESPGame in three.

MOSAIC reaches its best ranks under unequal availability, where the availability of a view decides how much its features are worth at deployment, and it ranks first also when the test views are complete, so the advantage does not depend on the test data being incomplete.

\textit{Robustness.} Even when the competitors are given stronger inputs, MOSAIC still ranks first, and the ranking also holds under other classifiers and under missingness that depends on the data (Section~S7 of the supplementary material). (i) With binary-relevance logistic regression in place of ML-kNN, MOSAIC again ranks first in all four scenarios and is significantly better than each of the nine competitors. Even with the mask-aware deep network DICNet \cite{liu2023dicnet} as the classifier on the six-view sets, MOSAIC still ranks first in all four scenarios, and its 200 features reach 95\% to 98\% of the average precision of the network on all 1600 (Table~S15). (ii) Even when the seven competitors that need complete views run in two stages, $k$-nearest-neighbour completion instead of the mean and then selection, MOSAIC still ranks first in all four scenarios and is significantly better than each competitor; the stronger imputation does not help the competitors (Tables~S16 and~S17). (iii) Even when the four competitors that discretise the features use the tie-aware bins of MOSAIC, MOSAIC still ranks first and is significantly better than each competitor (Table~S19). (iv) Under four mechanisms that violate Assumption~\ref{ass:mcar}, in which the presence of a view depends on an always-present screening view, on its own values, or, at two strengths, on the labels, MOSAIC ranks first in all eight combinations of mechanism and test views and is significantly better than all nine competitors in seven of them and than eight in the other (Table~S20). (v) MOSAIC ranks first at view missing rates from 0.1 to 0.7 and at label missing rates from 0 to 0.8, that is, even when every training label is known (Table~S21). (vi) When one data set of each of the three related pairs (VOC07 and Pascal07, MIRFlickr and MIRFlickr6, SCENE-MV and OBJECT) is removed, in each of the eight possible ways, and on the ten data sets published as multi-view data, MOSAIC again ranks first in all four scenarios (Table~S22).

\subsection{Recovery of the population selection}\label{sec:synthetic}
Theorem~\ref{thm:recovery} and Corollary~\ref{cor:samplesize} give a sufficient sample size that depends on the data through the size of the smallest co-observed table. We examine on synthetic data, whose population quantities can be computed exactly, whether this dependence governs recovery in practice. Two independent labels, with priors 0.4 and 0.3, are carried by latent variables with three values; twelve features in six views are noisy channels of these variables, and three of them are noisy copies, in other views, of the two features of the first view. Every view is present for half of the samples and every label is known for half of them, independently. The population sequence of the pattern-wise score with $K=5$, computed exactly, contains the three cross-view copies, which the score keeps as insurance in preference to features with weaker but non-redundant information; its margin is $\Delta=0.030$ nats. We compare MOSAIC with an estimator of the same score whose tables are computed on the samples with all six views present, with the pattern frequencies estimated from all samples, and count over 200 replicates how often each returns the population sequence.

\begin{figure}[t]
\centering
\includegraphics[width=\linewidth]{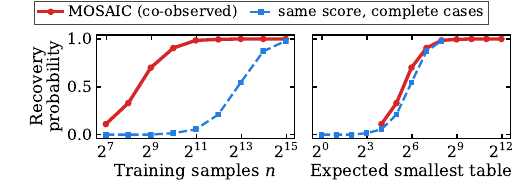}
\caption{Synthetic data: probability over 200 replicates that the five selections equal the population sequence, against the number of training samples (left) and the expected size of the smallest table (right), $n/8$ for MOSAIC and $n/128$ for the complete-case estimator of the same score.}\label{fig:synthetic}
\end{figure}

Fig.~\ref{fig:synthetic} shows that it is. MOSAIC recovers the population sequence in 90.5\% of the replicates with 1\,000 samples and in 98.5\% with 2\,000, whereas the complete-case estimator of the same score reaches 87\% with 16\,000 samples and 98\% with 32\,000, sixteen times as many. Plotted against the expected size of the smallest table, the two curves nearly coincide: recovery is governed by the size of the smallest table, and co-observed estimation makes it sixteen times larger.

\subsection{Co-occurrence of the views}\label{sec:cooccur}
Corollary~\ref{cor:insurance} predicts that charging redundancy only where both features are present matters most when the views are rarely present together. The main experiments compare the method as a whole; to isolate this rule we change only how often the views co-occur. On the eight sets of the first group, the views are split into two sources, the even-numbered and the odd-numbered views; the views of a source are present together and every source is present for half of the samples. Both sources are present for a share $s$ of the samples, only one of them for $\tfrac12-s$ each and neither for $s$, so that the probability that the other source is present when one is present, $2s$, runs from 0.1 to 1 while the availability of every view stays at one half. Labels, budgets, classifier and metrics are those of the main experiments, with three folds. On the same masks we compare MOSAIC with two variants: one that charges the redundancy of a candidate against every selected feature, whether or not its view is present in the pattern, and the pattern-agnostic variant that treats all views as present. By Proposition~\ref{prop:score}(iii) with $\rho=\tfrac12$ and $\gamma=2s$, whenever the first variant passes over a cross-source copy of a selected feature in favour of a feature that adds $g$ to its own source, it loses $\tfrac12\big[(1-2s)\,I-g\big]_+$ of deployment information, where $I$ is the relevance of the copy: the loss is largest when the sources rarely co-occur, decreases linearly in $2s$ and vanishes when they always co-occur.

\begin{figure}[t]
\centering
\includegraphics[width=\linewidth]{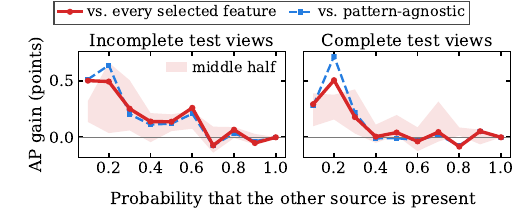}
\caption{Gain of MOSAIC in average precision over the variant that charges redundancy against every selected feature (red; shaded: the middle half of the eight data sets) and over the pattern-agnostic variant (blue, dashed), as a function of the probability that the other source is present when one source is present.}\label{fig:cooccur}
\end{figure}

Fig.~\ref{fig:cooccur} confirms the prediction. When the sources are rarely present together, MOSAIC is better on most data sets: at a co-occurrence probability of 0.1 it has the higher average precision than the first variant on 7 of the 8 data sets (exact Wilcoxon signed-rank test, $p=0.023$) and than the second on all 8 ($p=0.008$). The gain then decreases as the sources co-occur more and vanishes when they are always present together, where the rules coincide: the least-squares slope of the gain on the co-occurrence probability, fitted for every data set over the nine levels below 1, is negative on 6 of the 8 data sets against the first variant and on all 8 against the second (exact Wilcoxon test of the eight slopes against zero, $p=0.039$ and $p=0.008$). The selections show the mechanism directly: at a co-occurrence probability of 0.1 MOSAIC gives 32\% of the budget to the less represented source, the first variant 21\%, so MOSAIC keeps the features of the second source that cover the samples on which the first is missing. With complete test views the pattern is the same: at a co-occurrence probability of 0.1 MOSAIC is ahead of the first variant on 7 of the 8 data sets.

\subsection{Parameter sensitivity and running time}\label{sec:sensitivity}
MOSAIC has two parameters, fixed at $B=3$ and $c=\tfrac12$ in all other experiments. Varying one at a time on the 126 jobs of the main experiments, $B\in\{2,3,4,5\}$ and $c\in\{0,\tfrac14,\tfrac12,1,2\}$, MOSAIC keeps first place among the 10 methods in all four scenarios for every setting (Section~S5 of the supplementary material). Five bins give a larger lead than three in all four scenarios, so the default is a conservative choice. Without correction ($c=0$), the lead shrinks under unequal availability, where the supports of the tables differ most, from 1.75 to 1.60 rank positions with incomplete test views; corrections stronger than the first-order bias of Lemma~\ref{lem:bias} shrink it as well.

\label{sec:runtime}Measured on one job per data set, each method run alone with two threads on a laptop (Apple M5 Pro processor), MOSAIC needs 284\,s for the 13 jobs together, as long as TIME-FS. The four filters STFS, RRFS, LSRIFS and CIRFS need 0.72 to 1.41 times as long, DHLI 0.42 times, and TERUIMUFS and UGRFS 3.0 and 6.6 times as long even though they run on subsets of the training samples (Section~S6). The longest job of MOSAIC, ESPGame with 16\,654 training samples, 1\,600 candidate features and 268 labels, takes less than two minutes. On random subsets of this job, the time grows from 32\,s on a sixteenth of the training samples to 105\,s on all of them, and a straight line fits the five times with $R^2=0.999$ (28\,s plus 4.6\,s per 1\,000 training samples), the linear cost predicted in Section~\ref{sec:complexity}.

\section{Conclusion}\label{sec:conclusion}

Feature selection for multi-view multi-label data with missing views and missing labels has so far relied on methods built for other settings: supervised selectors that need complete data, applied after imputation, or unsupervised selectors for incomplete views that cannot use the labels. MOSAIC is, to our knowledge, the first supervised selector designed for this setting. It follows in one derivation from the information available at deployment, which decomposes over the view-availability patterns: a feature duplicating a selected feature of another view keeps the value of an insurance in proportion to how rarely the two views co-occur, so the pattern-wise witness rule charges redundancy only where both features are present; every term is estimated on its co-observed samples and calibrated for its support, and the population selection is recovered from a number of samples governed by how often pairs of views are present together. On 13 benchmarks in four scenarios, MOSAIC attained the best average rank against nine recent competitors from 2023 to 2026 and was significantly better than each, and the ranking held under other classifiers, imputations, missingness mechanisms and missing rates. It needs no imputation, no sample graph and only linear time.

Two directions remain open. The guarantees of MOSAIC assume views and labels missing independently of the data; in our experiments it also ranked first when the presence of the views depended on the data, and in that case the co-observed tables can be reweighted by estimated observation probabilities. When the deployment patterns differ from the training patterns, the pattern weights can be set to the deployment distribution, which turns the criterion into a tool for deciding which views to acquire.

\ifCLASSOPTIONcompsoc
  \section*{Acknowledgments}
\else
  \section*{Acknowledgment}
\fi
We thank the authors of \cite{han2024rrfs} for providing the five multi-view multi-label data sets of their study. The code, the experiment scripts and the raw results of every job are available on Zenodo (\url{https://doi.org/10.5281/zenodo.24912056}).

\bibliographystyle{IEEEtran}
\bibliography{refs}

\begin{thebibliography}{10}
\providecommand{\url}[1]{#1}
\csname url@samestyle\endcsname
\providecommand{\newblock}{\relax}
\providecommand{\bibinfo}[2]{#2}
\providecommand{\BIBentrySTDinterwordspacing}{\spaceskip=0pt\relax}
\providecommand{\BIBentryALTinterwordstretchfactor}{4}
\providecommand{\BIBentryALTinterwordspacing}{\spaceskip=\fontdimen2\font plus
\BIBentryALTinterwordstretchfactor\fontdimen3\font minus
  \fontdimen4\font\relax}
\providecommand{\BIBforeignlanguage}[2]{{%
\expandafter\ifx\csname l@#1\endcsname\relax
\typeout{** WARNING: IEEEtran.bst: No hyphenation pattern has been}%
\typeout{** loaded for the language `#1'. Using the pattern for}%
\typeout{** the default language instead.}%
\else
\language=\csname l@#1\endcsname
\fi
#2}}
\providecommand{\BIBdecl}{\relax}
\BIBdecl

\bibitem{zhang2020msfs}
Y.~Zhang, J.~Wu, Z.~Cai, and P.~S. Yu, ``Multi-view multi-label learning with
  sparse feature selection for image annotation,'' \emph{IEEE Trans.
  Multimed.}, vol.~22, no.~11, pp. 2844--2857, 2020.

\bibitem{hao2024hybrid}
P.~Hao, K.~Liu, and W.~Gao, ``Double-layer hybrid-label identification feature
  selection for multi-view multi-label learning,'' in \emph{Proc. AAAI Conf.
  Artif. Intell.}, vol.~38, no.~11, 2024, pp. 12\,295--12\,303.

\bibitem{hao2025ugrfs}
------, ``Uncertainty-aware global-view reconstruction for multi-view
  multi-label feature selection,'' in \emph{Proc. AAAI Conf. Artif. Intell.},
  vol.~39, no.~16, 2025, pp. 17\,068--17\,076.

\bibitem{hao2025embedded}
P.~Hao, W.~Gao, and L.~Hu, ``Embedded feature fusion for multi-view multi-label
  feature selection,'' \emph{Pattern Recognit.}, vol. 157, p. 110888, 2025.

\bibitem{han2024rrfs}
Q.~Han, L.~Hu, and W.~Gao, ``Feature relevance and redundancy coefficients for
  multi-view multi-label feature selection,'' \emph{Inf. Sci.}, vol. 652, p.
  119747, 2024.

\bibitem{gao2023stfs}
W.~Gao, P.~Hao, Y.~Wu, and P.~Zhang, ``A unified low-order
  information-theoretic feature selection framework for multi-label learning,''
  \emph{Pattern Recognit.}, vol. 134, p. 109111, 2023.

\bibitem{han2025lsrifs}
Q.~Han, Z.~Zhao, L.~Hu, and W.~Gao, ``Enhanced multi-label feature selection
  considering label-specific relevant information,'' \emph{Expert Syst. Appl.},
  vol. 264, p. 125819, 2025.

\bibitem{liu2026cirfs}
L.~Liu, X.~He, H.~Pan, Y.~Li, W.~Gao, J.~Wen, and W.~Ding, ``Multi-label
  feature selection under coverage imbalance and feature redundancy,''
  \emph{IEEE Trans. Knowl. Data Eng.}, vol.~38, no.~7, pp. 4601--4614, 2026.

\bibitem{liu2023dicnet}
C.~Liu, J.~Wen, X.~Luo, C.~Huang, Z.~Wu, and Y.~Xu, ``{DICNet}: Deep
  instance-level contrastive network for double incomplete multi-view
  multi-label classification,'' in \emph{Proc. AAAI Conf. Artif. Intell.},
  vol.~37, no.~7, 2023, pp. 8807--8815.

\bibitem{tan2018imvwl}
Q.~Tan, G.~Yu, C.~Domeniconi, J.~Wang, and Z.~Zhang, ``Incomplete multi-view
  weak-label learning,'' in \emph{Proc. 27th Int. Joint Conf. Artif. Intell.
  (IJCAI)}, 2018, pp. 2703--2709.

\bibitem{deng2026tucker}
T.~Deng, Z.~Zhang, Q.~Jia, and Y.~Chen, ``Tucker decomposition guided shared
  latent label learning for multi-view incomplete multi-label classification,''
  \emph{Inf. Fusion}, vol. 126, p. 103673, 2026.

\bibitem{huang2025timefs}
Y.~Huang, M.~Lu, W.~Huang, X.~Yi, and T.~Li, ``{TIME-FS}: Joint learning of
  tensorial incomplete multi-view unsupervised feature selection and
  missing-view imputation,'' in \emph{Proc. AAAI Conf. Artif. Intell.},
  vol.~39, no.~16, 2025, pp. 17\,503--17\,510.

\bibitem{yang2025tensor}
X.~Yang, H.~Che, and M.-F. Leung, ``Tensor-based unsupervised feature selection
  for error-robust handling of unbalanced incomplete multi-view data,''
  \emph{Inf. Fusion}, vol. 114, p. 102693, 2025.

\bibitem{qian2023survey}
W.~Qian, J.~Huang, F.~Xu, W.~Shu, and W.~Ding, ``A survey on multi-label
  feature selection from perspectives of label fusion,'' \emph{Inf. Fusion},
  vol. 100, p. 101948, 2023.

\bibitem{lee2013pmu}
J.~Lee and D.-W. Kim, ``Feature selection for multi-label classification using
  multivariate mutual information,'' \emph{Pattern Recognit. Lett.}, vol.~34,
  no.~3, pp. 349--357, 2013.

\bibitem{zhang2019lrfs}
P.~Zhang, G.~Liu, and W.~Gao, ``Distinguishing two types of labels for
  multi-label feature selection,'' \emph{Pattern Recognit.}, vol.~95, pp.
  72--82, 2019.

\bibitem{zhang2021dcr}
P.~Zhang and W.~Gao, ``Feature relevance term variation for multi-label feature
  selection,'' \emph{Appl. Intell.}, vol.~51, pp. 5095--5110, 2021.

\bibitem{fleuret2004}
F.~Fleuret, ``Fast binary feature selection with conditional mutual
  information,'' \emph{J. Mach. Learn. Res.}, vol.~5, pp. 1531--1555, 2004.

\bibitem{brown2012}
G.~Brown, A.~Pocock, M.-J. Zhao, and M.~Luj{\'a}n, ``Conditional likelihood
  maximisation: A unifying framework for information theoretic feature
  selection,'' \emph{J. Mach. Learn. Res.}, vol.~13, pp. 27--66, 2012.

\bibitem{zhang2025pseudo}
Y.~Zhang, J.~Tang, Z.~Cao, and H.~Chen, ``Sparse multi-label feature selection
  via pseudo-label learning and dynamic graph constraints,'' \emph{Inf.
  Fusion}, vol. 118, p. 102975, 2025.

\bibitem{deng2026decoupled}
W.~Deng, Y.~She, W.~Zheng, X.~He, T.~Qian, and W.~Ding, ``Fusing label
  correlation and adaptive feature weighting for decoupled multi-label feature
  selection,'' \emph{Inf. Fusion}, vol. 134, p. 104383, 2026.

\bibitem{li2025fusion}
Y.~Li, X.~Wang, X.~Yang, W.~Gao, W.~Ding, and T.~Li, ``Fusion-enhanced
  multi-label feature selection with sparse supplementation,'' \emph{Inf.
  Fusion}, vol. 117, p. 102813, 2025.

\bibitem{dai2025weaklabel}
J.~Dai, M.~Li, and C.~Zhang, ``Multi-label feature selection with missing
  labels by weak-label fusion fuzzy discernibility pair,'' \emph{Inf. Fusion},
  vol. 117, p. 102921, 2025.

\bibitem{dai2025missing}
J.~Dai, W.~Chen, and Y.~Qian, ``Multi-label feature selection with missing
  features via implicit label replenishment and positive correlation feature
  recovery,'' \emph{IEEE Trans. Knowl. Data Eng.}, vol.~37, no.~4, pp.
  2042--2055, 2025.

\bibitem{dai2025instance}
J.~Dai, W.~Chen, Y.~Qian, and W.~Pedrycz, ``Instance-dependent incomplete
  multi-label feature selection by fuzzy tolerance relation and fuzzy mutual
  implication granularity,'' \emph{IEEE Trans. Knowl. Data Eng.}, vol.~37,
  no.~10, pp. 5994--6008, 2025.

\bibitem{peng2026sehfs}
C.~Peng, Y.~Li, W.~Gao, J.~Wen, and W.~Ding, ``{SEHFS}: Structural
  entropy-guided high-order correlation learning for multi-view multi-label
  feature selection,'' \emph{IEEE Trans. Image Process.}, vol.~35, pp.
  10\,972--10\,986, 2026.

\bibitem{chen2026graph}
J.~Chen, P.~Zhang, Y.~Li, and W.~Gao, ``Graph-fusion guided data reconstruction
  for multi-view multi-label feature selection,'' \emph{Pattern Recognit.},
  vol. 179, p. 113692, 2026.

\bibitem{liu2026attention}
Y.~Liu, J.~Liu, and W.~Gao, ``Redundancy-optimized multi-head attention
  networks for multi-view multi-label feature selection,'' in \emph{Proc. AAAI
  Conf. Artif. Intell.}, vol.~40, no.~28, 2026, pp. 23\,945--23\,953.

\bibitem{dai2026commonality}
J.~Dai, Q.~Wu, and W.~Pedrycz, ``Noise-resistant commonality and individuality
  label learning for multiview multilabel feature selection using fuzzy mutual
  information,'' \emph{IEEE Trans. Cybern.}, vol.~56, no.~3, pp. 1479--1491,
  2026.

\bibitem{li2026balanced}
J.~Li, Z.~Xie, K.~Chen, L.~Shou, G.~Yuan, and G.~Chen, ``Balanced multi-view
  feature selection via differential information loss and
  {$\ell_{\ln,2}^{2}$}-norm regularization,'' \emph{IEEE Trans. Knowl. Data
  Eng.}, vol.~38, no.~12, pp. 7991--8008, 2026.

\bibitem{huang2023incremental}
Y.~Huang, K.~Guo, X.~Yi, Z.~Li, and T.~Li, ``Incremental unsupervised feature
  selection for dynamic incomplete multi-view data,'' \emph{Inf. Fusion},
  vol.~96, pp. 312--327, 2023.

\bibitem{yuan2012imsf}
L.~Yuan, Y.~Wang, P.~M. Thompson, V.~A. Narayan, and J.~Ye, ``Multi-source
  feature learning for joint analysis of incomplete multiple heterogeneous
  neuroimaging data,'' \emph{NeuroImage}, vol.~61, no.~3, pp. 622--632, 2012.

\bibitem{xiang2014isfs}
S.~Xiang, L.~Yuan, W.~Fan, Y.~Wang, P.~M. Thompson, and J.~Ye, ``Bi-level
  multi-source learning for heterogeneous block-wise missing data,''
  \emph{NeuroImage}, vol. 102, pp. 192--206, 2014.

\bibitem{little2019}
R.~J.~A. Little and D.~B. Rubin, \emph{Statistical Analysis with Missing Data},
  3rd~ed.\hskip 1em plus 0.5em minus 0.4em\relax Hoboken, NJ: Wiley, 2019.

\bibitem{miller1955}
G.~A. Miller, ``Note on the bias of information estimates,'' in
  \emph{Information Theory in Psychology: Problems and Methods}, H.~Quastler,
  Ed.\hskip 1em plus 0.5em minus 0.4em\relax Glencoe, IL: Free Press, 1955, pp.
  95--100.

\bibitem{everingham2010voc}
M.~Everingham, L.~Van~Gool, C.~K.~I. Williams, J.~Winn, and A.~Zisserman, ``The
  {PASCAL} visual object classes ({VOC}) challenge,'' \emph{Int. J. Comput.
  Vis.}, vol.~88, no.~2, pp. 303--338, 2010.

\bibitem{huiskes2008mirflickr}
M.~J. Huiskes and M.~S. Lew, ``The {MIR} {Flickr} retrieval evaluation,'' in
  \emph{Proc. 1st ACM Int. Conf. Multimedia Inf. Retr. (MIR)}, 2008, pp.
  39--43.

\bibitem{guillaumin2010multimodal}
M.~Guillaumin, J.~Verbeek, and C.~Schmid, ``Multimodal semi-supervised learning
  for image classification,'' in \emph{Proc. IEEE Conf. Comput. Vis. Pattern
  Recognit. (CVPR)}, 2010, pp. 902--909.

\bibitem{chua2009nuswide}
T.-S. Chua, J.~Tang, R.~Hong, H.~Li, Z.~Luo, and Y.~Zheng, ``{NUS-WIDE}: a
  real-world web image database from {National University of Singapore},'' in
  \emph{Proc. ACM Int. Conf. Image Video Retr. (CIVR)}, 2009, pp. 48:1--48:9.

\bibitem{tsoumakas2011mulan}
G.~Tsoumakas, E.~Spyromitros-Xioufis, J.~Vilcek, and I.~Vlahavas, ``{MULAN}: A
  {Java} library for multi-label learning,'' \emph{J. Mach. Learn. Res.},
  vol.~12, pp. 2411--2414, 2011.

\bibitem{sechidis2011}
K.~Sechidis, G.~Tsoumakas, and I.~Vlahavas, ``On the stratification of
  multi-label data,'' in \emph{Proc. Eur. Conf. Mach. Learn. Knowl. Discov.
  Databases (ECML PKDD)}, 2011, pp. 145--158.

\bibitem{zhang2007mlknn}
M.-L. Zhang and Z.-H. Zhou, ``{ML-KNN}: A lazy learning approach to multi-label
  learning,'' \emph{Pattern Recognit.}, vol.~40, no.~7, pp. 2038--2048, 2007.

\bibitem{demsar2006}
J.~Dem{\v{s}}ar, ``Statistical comparisons of classifiers over multiple data
  sets,'' \emph{J. Mach. Learn. Res.}, vol.~7, pp. 1--30, 2006.

\end{thebibliography}

\end{document}